\documentclass[10pt,twocolumn,letterpaper]{article}

\usepackage[pagenumbers]{cvpr} 

\definecolor{cvprblue}{rgb}{0.21,0.49,0.74}
\usepackage[pagebackref,breaklinks,colorlinks,allcolors=cvprblue]{hyperref}

\usepackage{booktabs}
\usepackage{multirow}
\usepackage{makecell}
\usepackage[table]{xcolor}
\usepackage{tcolorbox}

\usepackage{xcolor}
\definecolor{colepurple}{HTML}{9E75BC}

\def\confName{CVPR}
\def\confYear{2027}

\title{RuleZero: Rule-First Self-Play for Visual Reasoning}

\author{Yuan Zhang${}^{1}$, Junwen Pan${}^{2}$, Qizhe Zhang${}^{1}$, Tao Huang${}^{3}$, Jinchang Xu${}^{1}$, \\ Kuan Cheng${}^{1}$, Wen Zhou${}^{4}$, Shanghang Zhang${}^{1\dag}$ \\
{\normalsize \textsuperscript{1}School of Computer Science, Peking University}
{\normalsize \quad \textsuperscript{2}Tianjin University} \\
{\normalsize \quad \textsuperscript{3}Shanghai Jiao Tong University}
{\normalsize \quad \textsuperscript{4}Chinese Academy of Sciences} \\
{\hypersetup{urlcolor=colepurple}\url{https://yuanzhang.cc/RuleZero}}
}

\begin{document}
\maketitle
\addtocontents{toc}{\protect\setcounter{tocdepth}{0}}
\begin{abstract}
Self-play has emerged as a key paradigm for large language models to achieve recursive self-improvement through self-generated reasoning tasks.
However, existing self-play methods for vision-language models rely on external image collections or pseudo-labels. The reliance on pre-collected images inherently constrains the scope of generated tasks, while majority-voted pseudo-labels restrict the model's learning to collective consensus, ultimately bottlenecking its improvement potential.
In this work, we present \textbf{RuleZero}, a Rule-first Self-Improvement framework that enables VLMs to boost their reasoning capabilities via verified labels, requiring zero pre-collected visual data or human intervention.
Specifically, RuleZero employs three co-evolving roles initialized from a single base VLM: a Proposer that plans task rules, a Synthesizer that programmatically renders \textbf{rule-governed} visual tasks (e.g., grid transformations) with code-verified golden labels, and a Solver that resolves challenges through multimodal reasoning.
Furthermore, the rule-first formulation enables \textbf{Modality Mirror Views}: information-equivalent textual and visual encodings of the same task. Based on these views, we introduce a \textbf{Visual Bridging Reward} that prioritizes instances solvable through textual descriptions but challenging when presented visually, reducing reliance on modality-specific shortcuts.
Finally, the three roles are trained using Group Relative Policy Optimization, with visual bridging rewards for the Proposer and Synthesizer and correctness rewards for the Solver.
Experiments show that RuleZero achieves substantial gains in spatial intelligence, mathematics, and code with absolute zero data, demonstrating generalization beyond its self-generated visual reasoning tasks.
\end{abstract} 
\section{Introduction}
\label{sec:intro}

\begin{figure}
    \begin{center}
        \includegraphics[width=\linewidth]{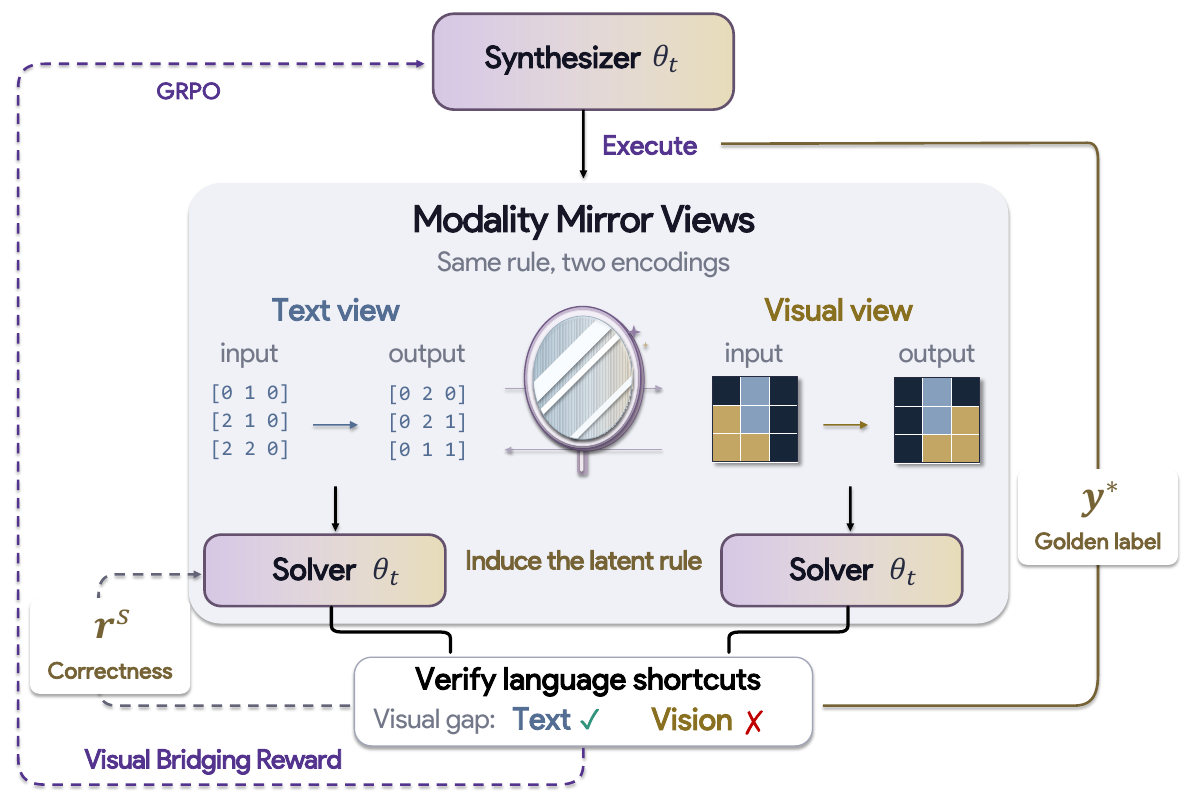}
    \end{center}
    \vspace{-4mm}
    \caption{\textbf{The overview of RuleZero.} It features \textit{rule-first} synthesis without external images, with verifiable golden labels and Modality Mirror Views that enable the Visual Bridging Reward.}
    \label{fig:teaser}
    \vspace{0mm}
\end{figure}    

\begin{figure*}
    \begin{center}
        \includegraphics[width=\linewidth]{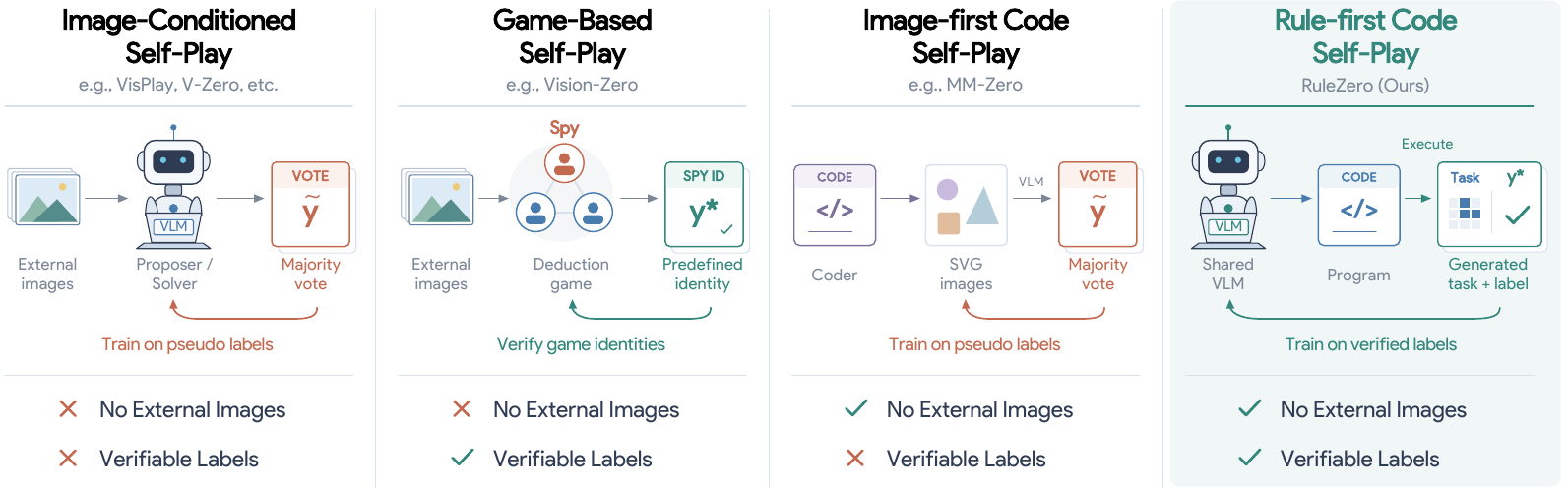}
    \end{center}
    \vspace{-4mm}
    \caption{\textbf{Comparison of VLM self-improvement paradigms.} 
    From left to right:
    \textbf{Image-Conditioned Self-Play} relies on external images and majority-vote labels.
    \textbf{Game-Based Self-Play} provides verifiable game supervision but still requires external images.
    \textbf{Image-first Code Self-Play} generates SVG images programmatically but retains majority-vote labels.
    \textbf{RuleZero} jointly generates rule-governed tasks and ground-truth labels through executable programs, enabling data-zero, self-verifiable improvement for complex visual reasoning.}
    \label{fig:comparision}
    \vspace{0mm}
\end{figure*}

Recent advances in Large Language Models (LLMs)~\cite{radford2019language, achiam2023gpt, touvron2023llama, peng2023instruction, guo2025deepseek} have highlighted the potential of Recursive Self-Improvement (RSI) to continually enhance intelligence, attracting growing research interest~\cite{zhao2026absolute, yang2026spell, fang2026serl, dong2025self, wei2026evo, vero}.
Among these approaches, self-play has emerged as a promising paradigm, enabling models to autonomously generate challenges, learn from their own solutions, and progressively improve their capabilities without external human supervision~\cite{zhao2026absolute, yang2026spell, fang2026serl, dong2025self}.

Building on this line of research, several studies~\cite{he2026visplay, wang2026v, thawakar2025evolmm, he2026active} have adapted self-play to Vision-Language Models (VLMs)~\cite{liu2023improvedllava, chen2024internvl, bai2025qwen3}. VisPlay~\cite{he2026visplay} introduces a framework with an image-conditioned questioner and a reasoner, while V-Zero~\cite{wang2026v} further employs dual-track reasoning rewards to generate challenging questions. \textit{However, these early image-conditioned approaches face two major limitations}. First, they rely on externally provided images for task generation, constraining the scope of tasks to pre-collected visual data and incurring additional data collection costs. Second, the labels for generated questions are typically obtained via majority voting over multiple rollouts, potentially limiting the reliability of the resulting supervision.

While subsequent efforts have partially mitigated these issues, \textit{none fully resolve both}. 
Vision-Zero~\cite{wang2026vision} improves supervision reliability through strategic self-play in visual social deduction games, where predefined spy identities provide verifiable labels. However, it still relies on externally supplied images, while its game-specific formulation may limit generalizability.
In contrast, MM-Zero~\cite{mmzero} uses a Coder to render concepts into SVG images, removing the need for pre-collected visual data. Nevertheless, it continues to derive supervision through majority voting, and its generated tasks primarily target general visual understanding. As summarized in Fig.~\ref{fig:comparision}, \textit{simultaneously achieving absolute data-zero task generation and reliable self-verification remains an open challenge}, especially for complex visual reasoning tasks.

To address this challenge, we propose \textbf{RuleZero}, a self-improvement framework for visual reasoning that requires neither pre-collected visual data nor pseudo-labels.
RuleZero comprises three co-evolving roles: a Proposer that designs task rules, a Synthesizer that instantiates them as visual tasks (\textit{e.g.}, grid transformations) with execution-verified answers, and a Solver that solves these tasks through multimodal reasoning.
Unlike the \textbf{image-first} pipeline of MM-Zero, where the Proposer infers answers from rendered images and majority voting stabilizes pseudo-labels, our \textbf{rule-first formulation treats the underlying rule as the primary task specification}, jointly governing task generation and label computation.
Beyond providing verifiable supervision, this rule-first specification enables Modality Mirror Views: information-equivalent textual and visual encodings of the same task.
As illustrated in Fig.~\ref{fig:teaser}, we use their performance gap to formulate a Visual Bridging Reward that prioritizes tasks solvable textually but challenging visually, targeting genuine visual reasoning gaps.
The three roles form an iterative feedback loop, with visual-bridging rewards for the Proposer and Synthesizer and task-correctness rewards for the Solver.


Extensive experiments across \textbf{17} benchmarks spanning \textbf{six} capability domains validate that RuleZero achieves substantial improvements over the base model. The gains are particularly pronounced in visual logic reasoning and math, where RuleZero markedly outperforms previous self-play methods. For instance, on Qwen3.5 9B, it surpasses MM-Zero~\cite{mmzero} by $4.3\%$ on BabyVision~\cite{chen2026babyvision} and VisPlay~\cite{he2026visplay} by $3.4\%$ on MathVerse~\cite{zhang2024mathverse}. Notably, although RuleZero is trained through self-generated visual reasoning tasks, its improvements generalize beyond the primary training domains to spatial intelligence and code, achieving a +$5.7$ gain over the base model on LiveCodeBench v5.

In summary, our contributions are threefold:
\begin{enumerate}
  \item We propose RuleZero, a rule-first self-improvement framework that co-evolves task proposal, synthesis, and solving without pre-collected images or pseudo-labels, while each executable rule jointly generates a visual task and its ground-truth answer.

  \item We introduce Modality Mirror Views enabled by the rule-first formulation, and a Visual Bridging Reward to prioritize tasks that the model can solve textually but not visually, directly targeting its visual reasoning gaps.

  \item We evaluate RuleZero in six capability domains. It consistently improves the base model, outperforms prior VLM self-play methods, and transfers effectively to out-of-domain tasks (\textit{e.g.}, code).
\end{enumerate}
\section{Related Work}

\begin{figure*}[t]
    \begin{center}
        \includegraphics[width=\linewidth]{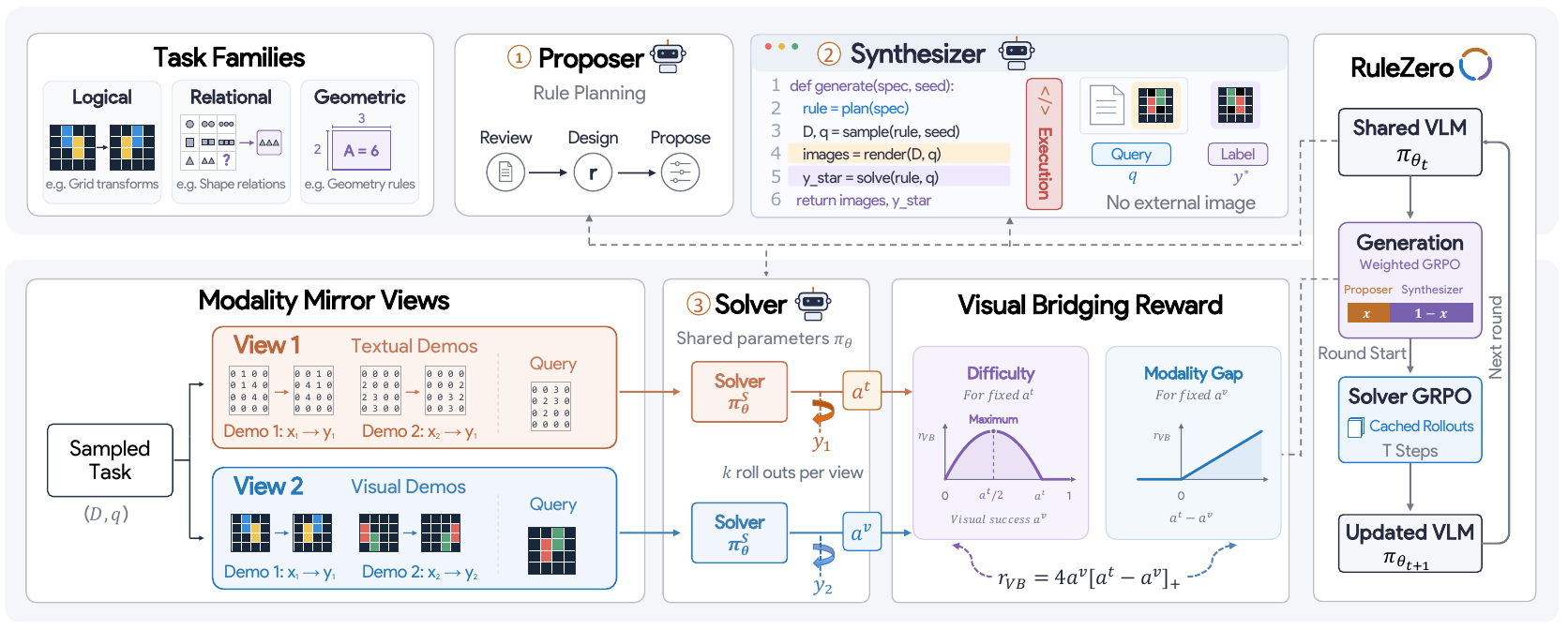}
    \end{center}
    \vspace{-4mm}
    \caption{\textbf{Architecture of RuleZero.} The Proposer plans rules, and the Synthesizer implements them as programs that generate visual tasks and execution-verified labels. Modality Mirror Views enable the Visual Bridging Reward, balancing visual difficulty and textual-visual performance gaps. GRPO updates the shared VLM, forming a self-improvement loop. Best viewed in color.}
    \label{fig:method}
    \vspace{-2mm}
\end{figure*}

Inspired by the success of self-improvement in large language models (LLMs), recent studies have begun extending this paradigm to vision-language models (VLMs). Compared with the unimodal language setting, VLMs face the additional challenge of improving \textit{visual understanding}. Existing methods can be broadly divided into two branches: image-dependent methods, which build on real-world visual data, and image-free methods~\cite{bousselham2026vold}, which seek to improve multimodal reasoning without externally sourced images.

\subsection{Image-based Multimodal Self-Improvement}
Image-based methods leverage external unlabeled visual data to construct supervision through self-play and role specialization. Vision-Zero~\cite{wang2026vision} formulates this process as a visual ``\textit{Who Is the Spy}'' game, where agents develop strategic reasoning through asymmetric interactions. VisPlay~\cite{he2026visplay} and EvoLMM~\cite{thawakar2025evolmm} instead adopt questioner-solver co-evolution: the former optimizes question difficulty and answer consistency, while the latter derives continuous rewards among multiple responses. V-Zero~\cite{wang2026v} designs a dual-track reward that contrasts intuitive and deliberative predictions to identify reasoning-intensive questions, together with majority-voted pseudo-labels for solver optimization. Moving beyond passive learning from fixed image collections, Active Zero~\cite{he2026active} employs a co-evolving Searcher, Questioner, and Solver to retrieve images near the capability frontier and construct an adaptive visual curriculum. Despite reducing reliance on manual annotations, these methods are still dependent on external images, which limits customization to the model's fine-grained abilities and undermines the scalability of self-improvement.

\subsection{Image-free Multimodal Self-Improvement}
Image-free approaches can be broadly divided into two categories. The first bypasses the visual modality during post-training: methods such as Praxis-VLM~\cite{hu2026praxis} and X-Reasoner~\cite{liu2025x} transfer reasoning capabilities learned from text-only data to multimodal inference. 
The absence of visual grounding allows improvements to be driven predominantly by language priors, \textit{potentially reinforcing language-only shortcuts rather than genuine visual reasoning}. 
The second category synthesizes visual experience internally. MM-Zero~\cite{mmzero} employs a Proposer to describe general visual scenes and formulate questions, and a Coder to render them as SVG images. However, MM-Zero labels questions through majority voting, \textit{restricting supervision within model consensus}.
In contrast, RuleZero synthesizes \textit{rule-governed} visual abstraction tasks with execution-verified golden labels, shifting the focus from general visual understanding to complex multi-step reasoning. Besides, Modality Mirror Views enforce the model to reduce its reliance on linguistic shortcuts and strengthen visual induction.
\section{Proposed Approach: RuleZero}
\label{sec:method}

\begin{figure*}[t]
    \begin{center}
        \includegraphics[width=\linewidth]{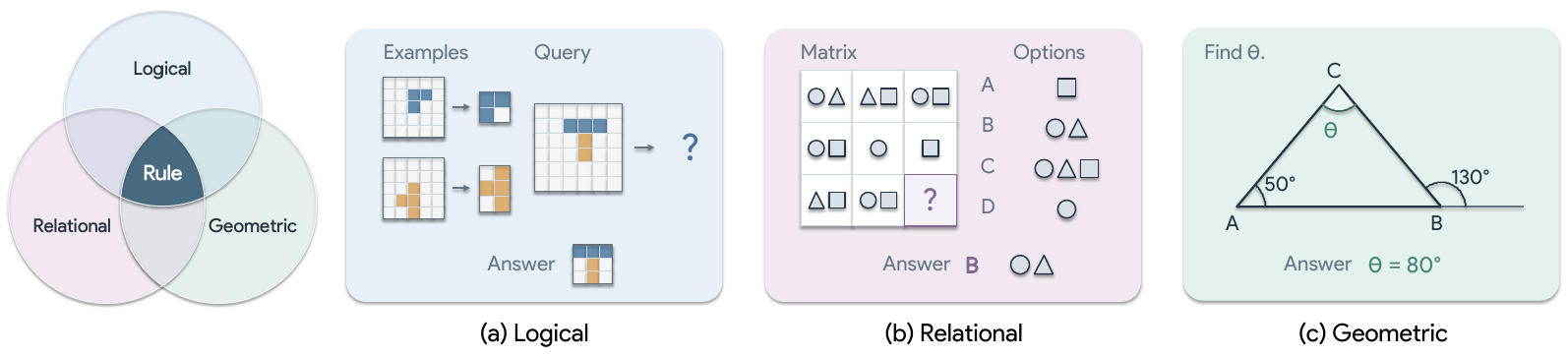}
    \end{center}
    \vspace{-4mm}
    \caption{\textbf{Visualization of self-verifiable tasks constructed by the Synthesizer in RuleZero}, which are governed by specific rules.}
    \label{fig:task_families}
    \vspace{-3mm}
\end{figure*}

In this section, we present our RuleZero, a \textit{rule-first} framework that improves visual reasoning without collecting training images or pseudo-labels. We first formulate the learning problem, then describe our task families and rule-first generation process. We further introduce Modality Mirror Views and the Visual Bridging Reward to guide task generation, followed by iterative optimization of the shared policy. The overall pipeline is illustrated in Fig.~\ref{fig:method}.

\subsection{Problem Formulation}
\label{sec:formulation}

We consider a VLM $\pi_\theta$ that generates and solves visual reasoning tasks without pre-collected images or answer annotations. Each task is instantiated from a generating rule as $\mathcal{T}=(s,q,y^*)$, with task configuration $s$, question $q$, and reference answer $y^*$. Its visual input $x^{\mathrm{v}}$ is constructed from $(s,q)$ and excludes $y^*$. At round $t$, $\mathcal{D}_t$ denotes the task distribution generated and selected using $\pi_{\theta_t}$. For $\mathcal{T}\sim\mathcal{D}_t$, the Solver samples $\hat{y}\sim\pi_\theta^{\mathrm{S}}(\cdot\mid x^{\mathrm{v}})$ to maximize expected answer correctness:
\begin{equation}
    \mathcal{J}_{\mathrm{solve}}(\theta;\mathcal{D}_t)
    =\mathbb{E}_{\mathcal{T},\hat{y}}
    \left[\nu(\hat{y},y^*)\right],
    \label{eq:solve_objective}
\end{equation}
where $\nu(\hat{y},y^*)\in\{0,1\}$ verifies answer correctness. This setting requires both reliable reference answers and task generation that responds to the model's current capabilities.

\subsection{Rule-First Verifiable Task Generation}
\label{sec:rule_first}

To supply candidate tasks for $\mathcal{D}_t$, RuleZero uses two generation roles of the shared policy: the Proposer $\pi_\theta^{\mathrm{P}}$ designs task rules, and the Synthesizer $\pi_\theta^{\mathrm{G}}$ writes executable programs that instantiate these rules, compute reference answers, and render task images.

\subsubsection{Visual Reasoning Task Families}
\label{sec:task_families}

Selecting appropriate seed visual tasks is crucial for enabling self-improvement. We focus on tasks that admit programmatically computed answers and equivalent textual descriptions, thereby supporting both self-verification and cross-modal comparison. Ultimately, our initial task space comprises \emph{Logical}, \emph{Relational}, and \emph{Geometric} tasks (see Fig.~\ref{fig:task_families} for examples). We describe each task family below.

\paragraph{Logical.}
These tasks require inferring a grid transformation from input-output demonstrations and applying it to a new input. Rules include spatial transformations, color mappings, object rearrangements, etc. The task configuration contains the demos and query grid, and the target is the transformed output grid.

\paragraph{Relational.}
These tasks require completing a visual matrix by identifying relations among object attributes, such as shape, count, size, and position. The task configuration contains an incomplete matrix and candidate panels. The Solver selects the candidate that satisfies the relations demonstrated by the observed panels.

\paragraph{Geometric.}
These tasks require deriving an unknown quantity from a diagram and its given measurements or constraints. We construct geometric configurations involving lengths, angles, or areas, and ask the Solver to compute the target quantity. The figure and stated conditions jointly specify the problem.

In summary, the above tasks are rule-governed and can be generated programmatically, with corresponding images readily rendered. They serve as the seed tasks for bootstrapping RuleZero. More details are provided in Appendix~\ref{app:task_details}.

\subsubsection{From Rule Proposals to Executable Tasks}
\label{sec:program_synthesis}

Given a task-family specification $\mathcal{F}$ from the task space above, the
Proposer generates a rule plan $\rho$, using $\mathcal{M}_t$ as historical
context to avoid repeating previously validated task families and to account
for their measured Solver success rates. We initialize
$\mathcal{M}_0=\varnothing$ and update the memory after each round with newly
validated tasks and their measured success rates.
The plan defines the underlying rule, admissible parameter ranges, and
constraints for constructing valid instances. Conditioned on $\rho$, the
Synthesizer then produces an executable program $p$:
\begin{equation}
    \begin{aligned}
        \rho &\sim \pi_{\theta_t}^{\mathrm{P}}
          (\cdot\mid\mathcal{F},\mathcal{M}_t),\\
        p &\sim \pi_{\theta_t}^{\mathrm{G}}(\cdot\mid\rho).
    \end{aligned}
    \label{eq:rule_program}
\end{equation}
Executing $p$ with random state $z$ instantiates a task:
\begin{equation}
    (s,q,y^*)=\mathcal{E}(p;z).
    \label{eq:execute_task}
\end{equation}
Specifically, the program samples a configuration $s$, constructs a question
$q$, and computes its reference answer $y^*$ according to the proposed rule.
This computation is task-family-specific: logical rules generate both the
demonstration outputs and the query answer; relational rules determine the
missing panel and its choice index; and geometric rules derive the requested
quantity from the sampled configuration. The program then renders $s$ as an
image and pairs it with $q$ to form $x^{\mathrm{v}}$. Crucially, $y^*$ is
computed from the underlying configuration before rendering, so obtaining a
reference answer does not require the model to interpret its own generated
image.

\paragraph{Program and Instance Validation.}
Let the task $\mathcal{T}=\mathcal{E}(p;z)=(s,q,y^*)$. We retain $\mathcal{T}$ only if
\begin{equation}
    \begin{aligned}
        v_{\mathrm{val}}(p,z;\mathcal{F},\mathcal{M}_t)
        &=v_{\mathrm{prog}}(p,z)\,
          v_{\mathrm{inst}}(\mathcal{T};\mathcal{F})\\
        &\quad\cdot v_{\mathrm{nov}}(p,\mathcal{T};\mathcal{M}_t)=1,
    \end{aligned}
    \label{eq:task_validation}
\end{equation}
where all three terms are binary. Specifically, $v_{\mathrm{prog}}$ checks successful
execution and deterministic replay under a fixed random state.
$v_{\mathrm{inst}}$ enforces task-family-specific structural constraints and
rejects invalid or degenerate instances. Finally, $v_{\mathrm{nov}}$ compares
both program and instance fingerprints against $\mathcal{M}_t$ to remove
duplicates. Each retained task is paired with a family-specific verifier
$\nu$, which compares the Solver output against its \textbf{program-computed label} $y^*$.

\subsection{Modality Mirrors for Visual Improvement}
\label{sec:visual_bridging}

A valid task may still be too difficult because of its underlying rule rather than its visual presentation. Therefore, we use paired textual and visual views to assess rule solvability and direct task generation toward \textit{visual weaknesses}.

\paragraph{Modality Mirror Views.}
From the same task configuration $s$ and question $q$, we construct
\begin{equation}
        x^{\mathrm{t}}=(\mathcal{S}(s),q), \quad x^{\mathrm{v}}=(\mathcal{R}(s),q),
    \label{eq:mirror_views}
\end{equation}
where $\mathcal{S}$ serializes the configuration and $\mathcal{R}$ renders it. The
visual view $x^{\mathrm{v}}$ is the Solver input in Eq.~\eqref{eq:solve_objective}. The rule-first formulation enables the textual view to losslessly \textit{mirror} the information in the image (\textit{e.g.}, encoding grids as symbolic matrices). Both views preserve the task's visible information, question, and answer space. For each view, the same Solver samples $K$ responses with matched settings. Its empirical success rate in modality $m\in\{\mathrm{t},\mathrm{v}\}$ is
\begin{equation}
    a^m=\frac{1}{K}\sum_{k=1}^{K}
    \nu(\hat{y}_k^m,y^*),\qquad
    \hat{y}_k^m\sim\pi_\theta^{\mathrm{S}}(\cdot\mid x^m).
    \label{eq:view_success}
\end{equation}
Here, $a^{\mathrm{t}}$ and $a^{\mathrm{v}}$ denote the Solver's success rates on the textual and visual views of the same task, respectively.

\paragraph{Visual Bridging Reward.}
Since the two views convey the same task, high textual success coupled with visual errors suggests an opportunity for visual improvement. We weight the positive modality gap by visual success to favor tasks that remain challenging while yielding successful visual trajectories. The Visual Bridging Reward is
\begin{equation}
    r_{\mathrm{VB}}(\mathcal{T})=
    4a^{\mathrm{v}}\left[a^{\mathrm{t}}-a^{\mathrm{v}}\right]_+,
    \label{eq:bridging_reward}
\end{equation}
where $[u]_+=\max(u,0)$ and the factor $4$ normalizes the reward to $[0,1]$. For fixed $a^{\mathrm{t}}>0$, the reward favors \emph{intermediate difficulty}, peaking at $a^{\mathrm{v}}=a^{\mathrm{t}}/2$. For fixed $a^{\mathrm{v}}>0$, it increases linearly with the positive \emph{modality gap} $[a^{\mathrm{t}}-a^{\mathrm{v}}]_+$ (as shown in Fig.~\ref{fig:method}). It vanishes when $a^{\mathrm{v}}=0$ or $a^{\mathrm{v}}\geq a^{\mathrm{t}}$. We aim for these visual gains to generalize to out-of-distribution (OOD) tasks.

\subsection{Iterative Self-Improvement}
\label{sec:recursive_training}

The generated tasks provide training data for the Solver, whose performance in turn guides subsequent task generation. We close this feedback loop by defining rewards for all three roles and asynchronously updating their shared policy.

\paragraph{Three Role Rewards.}
For a plan $\rho$ with $J$ child programs, the Synthesizer and Proposer rewards are:
\begin{equation}
    \begin{aligned}
        r_{\mathrm{G}}(p)&=
        \begin{cases}
            r_{\mathrm{VB}}(\mathcal{T}), & \text{if valid},\\
            -1, & \text{otherwise},
        \end{cases}\\
        r_{\mathrm{P}}(\rho)&=\frac{1}{J}\sum_{j=1}^{J}r_{\mathrm{G}}(p_j).
    \end{aligned}
    \label{eq:generation_rewards}
\end{equation}
Averaging over all child programs encourages implementable plans. Valid tasks with $0<a^{\mathrm{v}}<1$ form $\mathcal{D}_t$, retaining both correct and incorrect visual rollouts for learning. Their Solver trajectories
receive correctness rewards:
\begin{equation}
    r_{\mathrm{S}}(\hat{y})=\nu(\hat{y},y^*).
    \label{eq:solver_reward}
\end{equation}
Textual trajectories guide generation but are excluded from Solver training.

\paragraph{Shared Policy Updates.}
Using group relative policy optimization, we \textit{asynchronously} update the shared policy first on Proposer and Synthesizer trajectories, then on Solver trajectories. Both stages use trajectories collected before any update. Despite the resulting policy lag for Solver training, optimization remains stable in practice. The updated policy and memory guide task generation in the next round.
\section{Experiments}

\definecolor{mygray}{gray}{.92}
\begin{table*}[t]
\centering
\footnotesize
\renewcommand{\arraystretch}{1.3}
\setlength{\tabcolsep}{3.5pt}
\caption{\textbf{Performance of RuleZero with two other categories of self-play methods across seventeen benchmarks and three model scales.} Avg. denotes the \textit{macro-average} across the six capability domains. Each benchmark is evaluated three times, and the mean score is reported. Here we use the official evaluation prompts without modification to ensure a fair comparison.}
\label{tab:evaluation_results}

\begin{tabular}{l|cccc|@{\hspace{5pt}}cccc|@{\hspace{5pt}}cccc@{}}
\toprule
\multirow{2}{*}{\textbf{Benchmark}}
& \multicolumn{4}{c}{%
  \raisebox{-0.3em}{\includegraphics[height=1.3em]{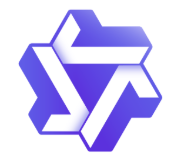}}%
  \hspace{0.2em}\textbf{Qwen3.5 4B}}
& \multicolumn{4}{c}{%
  \raisebox{-0.3em}{\includegraphics[height=1.3em]{fig/qwen.png}}%
  \hspace{0.2em}\textbf{Qwen3.5 9B}}
& \multicolumn{4}{c}{%
  \raisebox{-0.3em}{\includegraphics[height=1.3em]{fig/qwen.png}}%
  \hspace{0.2em}\textbf{Qwen3.5 27B}} \\
\cmidrule(lr){2-5}
\cmidrule(lr){6-9}
\cmidrule(lr){10-13}
& \textbf{Base} & \textbf{VisPlay}
& \textbf{MMZero} & \textbf{RuleZero}
& \textbf{Base} & \textbf{VisPlay}
& \textbf{MMZero} & \textbf{RuleZero}
& \textbf{Base} & \textbf{VisPlay}
& \textbf{MMZero} & \textbf{RuleZero} \\

\midrule
\rowcolor{mygray}
\multicolumn{13}{c}{\textit{Visual Logic Reasoning}} \\
LogicVista     & 69.7 & \textbf{72.0} & 70.2 & 70.9 & 73.2 & 75.0 & 75.5 & \textbf{77.2} & 61.6 & 62.0 & 63.6 & \textbf{67.0} \\
VisuLogic      & 25.9 & 27.7 & 27.2 & \textbf{28.1} & 28.0 & 29.8 & 29.4 & \textbf{32.2} & 27.6 & 28.2 & 28.9 & \textbf{30.8} \\
MARVEL         & 39.5 & \textbf{42.5} & 41.2 & \textbf{42.5} & 46.0 & 47.2 & 48.1 & \textbf{51.1} & 54.7 & 54.6 & 56.5 & \textbf{57.9} \\

\midrule
\rowcolor{mygray}
\multicolumn{13}{c}{\textit{Visual Math}} \\
WeMath         & 74.4 & 76.0 & 77.2 & \textbf{77.4} & 78.5 & 80.3 & 81.0 & \textbf{82.4} & 77.8 & 78.2 & 80.1 & \textbf{83.8} \\
MathVerse      & 28.0 & 29.6 & 30.5 & \textbf{31.9} & 27.1 & 30.2 & 32.1 & \textbf{33.6} & 33.3 & 35.2 & 39.2 & \textbf{39.7} \\
MathVista      & 72.2 & 73.8 & 73.5 & \textbf{74.8} & 77.3 & 76.9 & 77.1 & \textbf{79.0} & 77.4 & 75.8 & 77.0 & \textbf{79.6} \\

\midrule
\rowcolor{mygray}
\multicolumn{13}{c}{\textit{General Visual Understanding}} \\
MMMU           & 68.3 & 70.1 & 69.4 & \textbf{71.1} & 71.0 & 73.2 & 73.8 & \textbf{76.3} & 76.1 & 77.1 & \textbf{78.6} & 77.4 \\
MMMU-Pro       & 66.1 & 67.3 & 65.6 & \textbf{67.6} & 70.0 & 71.8 & 72.3 & \textbf{74.1} & 76.4 & \textbf{77.9} & 77.0 & 77.6 \\
HallusionBench & 61.2 & 64.5 & 63.0 & \textbf{64.8} & 62.2 & 63.2 & 64.5 & \textbf{65.6} & 63.9 & 63.7 & \textbf{66.5} & 64.9 \\

\midrule
\rowcolor{mygray}
\multicolumn{13}{c}{\textit{Comprehensive Perception}} \\
BabyVision      & 17.3 & 19.6 & 18.0 & \textbf{20.9} & 24.7 & 26.2 & 24.1 & \textbf{28.4} & 33.8 & 33.2 & 34.1 & \textbf{37.7} \\
PerceptionBench & 32.6 & \textbf{35.6} & 33.8 & 35.3 & 35.9 & 37.6 & 36.5 & \textbf{40.3} & 44.8 & 45.1 & 45.3 & \textbf{45.6} \\

\midrule
\rowcolor{mygray}
\multicolumn{13}{c}{\textit{Spatial Intelligence}} \\
ERQA       & 33.8 & 35.9 & 35.5 & \textbf{38.3} & 42.5 & 43.2 & 43.9 & \textbf{44.9} & 34.3 & 33.8 & 35.6 & \textbf{38.5} \\
DA-2K      & 71.6 & 73.3 & 72.2 & \textbf{77.7} & 70.5 & 72.1 & 72.4 & \textbf{74.6} & 53.8 & 54.2 & 55.6 & \textbf{64.1} \\
MMSIBench  & 27.5 & 29.6 & 27.9 & \textbf{32.2} & 30.9 & 32.3 & 32.5 & \textbf{36.9} & 35.1 & 35.3 & 36.6 & \textbf{39.4} \\

\midrule
\rowcolor{mygray}
\multicolumn{13}{c}{\textit{Code Generation}} \\
HumanEvalPlus & 75.6 & 76.1 & 76.3 & \textbf{77.4} & 81.1 & 81.7 & 82.3 & \textbf{83.5} & 91.5 & 91.6 & \textbf{92.7} & 92.1 \\
MBPPPlus      & 58.3 & 59.8 & 61.7 & \textbf{63.5} & 63.5 & 64.8 & 65.2 & \textbf{66.2} & 73.0 & 73.6 & 74.6 & \textbf{79.8} \\
LiveCodeBench & 55.4 & 56.9 & 56.1 & \textbf{57.7} & 64.7 & 63.7 & 64.3 & \textbf{70.4} & 76.0 & 74.3 & 75.5 & \textbf{78.6} \\

\midrule
\textbf{Avg.} & 50.1 & 52.1 & 51.4 & \textbf{53.3} & 54.3 & 55.6 & 55.9 & \textbf{58.4} & 57.2 & 57.4 & 58.7 & \textbf{60.9} \\

\bottomrule
\end{tabular}%
\end{table*}

In this section, we validate our method within vision-language models on comprehensive multimodal benchmarks to assess its generality and effectiveness.

\paragraph{Benchmarks.} RuleZero is extensively evaluated on \textbf{seventeen} benchmarks, covering visual logic reasoning (\textit{e.g.}, LogicVista \cite{xiao2024logicvista}, VisuLogic \cite{xu2026visulogic}, MARVEL \cite{jiang2024marvel}), visual mathematical reasoning (\textit{e.g.}, WeMath \cite{qiao2025wemath}, MathVerse \cite{zhang2024mathverse}, MathVista \cite{lu2024mathvista}), general visual understanding (\textit{e.g.}, MMMU \cite{yue2024mmmu}, MMMU-Pro \cite{yue2025mmmupro}, HallusionBench \cite{guan2024hallusionbench}), foundational perception (\textit{e.g.}, BabyVision \cite{chen2026babyvision}, PerceptionBench \cite{lin2026perceptionbench}), spatial intelligence (\textit{e.g.}, ERQA \cite{gemini2025robotics}, DA-2K \cite{yang2024depthanythingv2}, MMSIBench \cite{yang2026mmsibench}), and code generation (\textit{e.g.}, HumanEvalPlus \cite{liu2023evalplus}, MBPPPlus \cite{liu2023evalplus}, LiveCodeBench \cite{jain2024livecodebench}).

\paragraph{Implementation Details.}
We evaluate RuleZero on an advanced VLM backbone: Qwen3.5~\cite{qwen3.5}.
Qwen3.5 adopts early-fusion multimodal training and a hybrid architecture combining Gated DeltaNet with gated attention.
We initialize a single policy from the corresponding pretrained checkpoint and share it across the Proposer, Synthesizer, and Solver. Training runs for 36 steps, with checkpoints saved at steps 12, 24, and 36.
Further details on the training setup and training time are provided in Appendix \ref{app:training_details} and \ref{app:training_time}.

\paragraph{Main Results.}
As shown in Tab.~\ref{tab:evaluation_results}, RuleZero achieves the highest macro-average at every scale, improving over the 4B, 9B, and 27B base models by $3.2$, $4.1$, and $3.7$ points, respectively. These gains are not consistent with model size, suggesting that a stronger base model does not necessarily translate into greater benefits from self-improvement. The 9B model improves all $17$ benchmarks, with particularly strong gains of $4.4$ and $4.3$ points in Visual Logic Reasoning and General Visual Understanding. This pattern is consistent with the intended role of the Visual Bridging Reward.

The comparisons further suggest that self-improvement depends on both task construction and supervision quality. VisPlay, which lacks a code-driven component, shows coding gains of only $0.3$ points at 9B, and declines by $0.3$ points at 27B. In contrast, RuleZero instead gains $3.6$ and $3.3$ points. Thus, visual self-play alone provides limited transfer to programming in our evaluation. RuleZero also exceeds MMZero by $1.9$, $2.5$, and $2.2$ points on macro-average, consistent with the hypothesis that less reliable labels constrain self-generated training. Furthermore, our method performs well on out-of-domain benchmarks.
\begin{figure*}[t]
    \begin{center}
        \includegraphics[width=\linewidth]{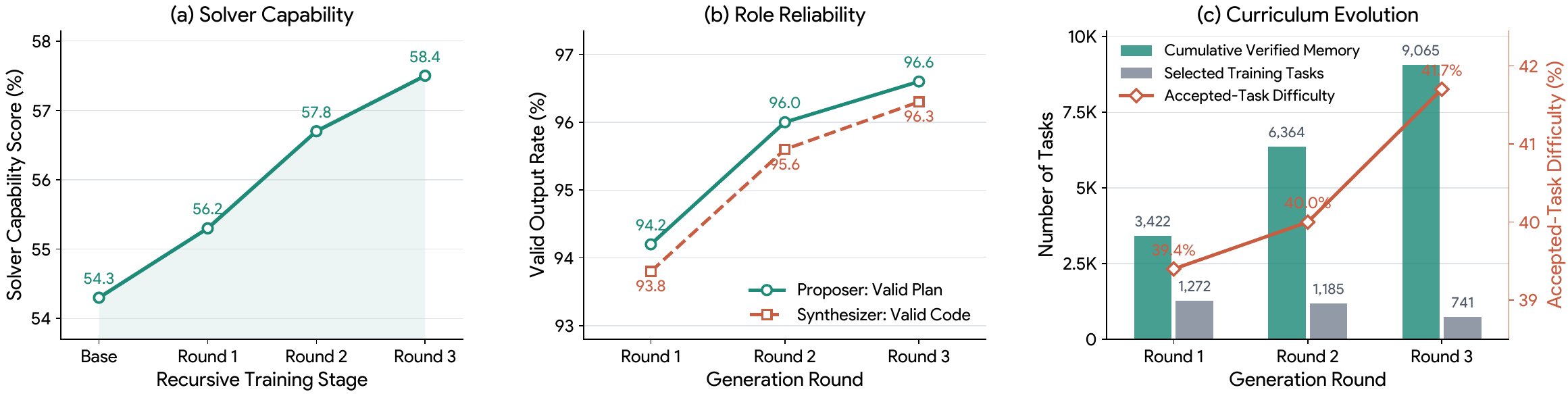}
    \end{center}
    \vspace{-4mm}
    \caption{\textbf{Role-wise dynamics over three iterative self-improvement rounds of RuleZero.}
    (a) The Solver capability score increases after every update.
    (b) Both the Proposer's valid plan and the Synthesizer's valid code rate improve across rounds.
    (c) The verified task memory expands and accepted tasks become progressively harder, while fewer tasks are ultimately retained for training.}
    \label{fig:recursive_self_improvement}
    \vspace{0mm}
\end{figure*}
\section{Analysis}

\subsection{Analysis on the Stability of Self-Improvement}
\label{sec:recursive_improvement_analysis}

We examine whether RuleZero realizes a stable self-improvement process rather than repeatedly generating independent training sets on Qwen3.5 9B. As shown in Fig.~\ref{fig:recursive_self_improvement}(a), the Solver average score improves from $54.3$ for the base model to $56.2$, $57.8$, and $58.4$ after the three rounds. The two generation roles improve simultaneously: the Proposer's valid plan rate rises from $94.2\%$ to $96.6\%$, while the Synthesizer's valid code rate rises from $93.8\%$ to $96.3\%$. 
Besides, the generated tasks evolve with the policy. The verified task memory grows from $3{,}422$ to $6{,}364$ and then $9{,}065$ tasks, while the average aepted task difficulty increases from $39.4\%$ to $40.0\%$ and then $41.7\%$, moving closer to the target of $50\%$. Meanwhile, the final balanced training set contains $1{,}272$, $1{,}185$, and $741$ tasks across the three rounds, respectively. We attribute this reduction to increasingly selective novelty checks as the memory expands, coupled with a more demanding Solver frontier. Eventually, these dynamics expose the complete feedback loop: a stronger Solver informs the next generation round, more reliable Proposer and Synthesizer roles expand the verified task memory, and the resulting harder curriculum supplies the subsequent policy update.

\subsection{Analysis on the Reliability of Labels}
\label{sec:labeling_ablation}

\begin{figure}
    \begin{center}
        \includegraphics[width=0.95\linewidth]{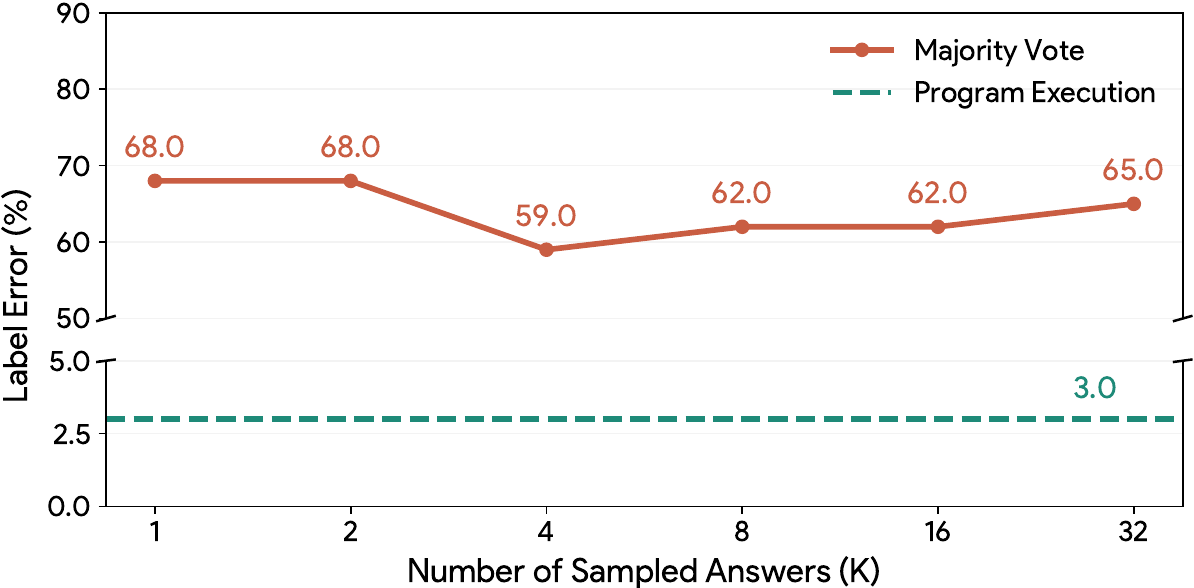}
    \end{center}
    \vspace{-4mm}
    \caption{\textbf{Comparison of image-first and rule-first label generation.} Experiment is on $100$ relational tasks using Qwen3.5-9B.}
    \label{fig:majority_vote_error_curve}
    \vspace{0mm}
\end{figure}  

\begin{figure}
    \begin{center}
        \includegraphics[width=0.95\linewidth]{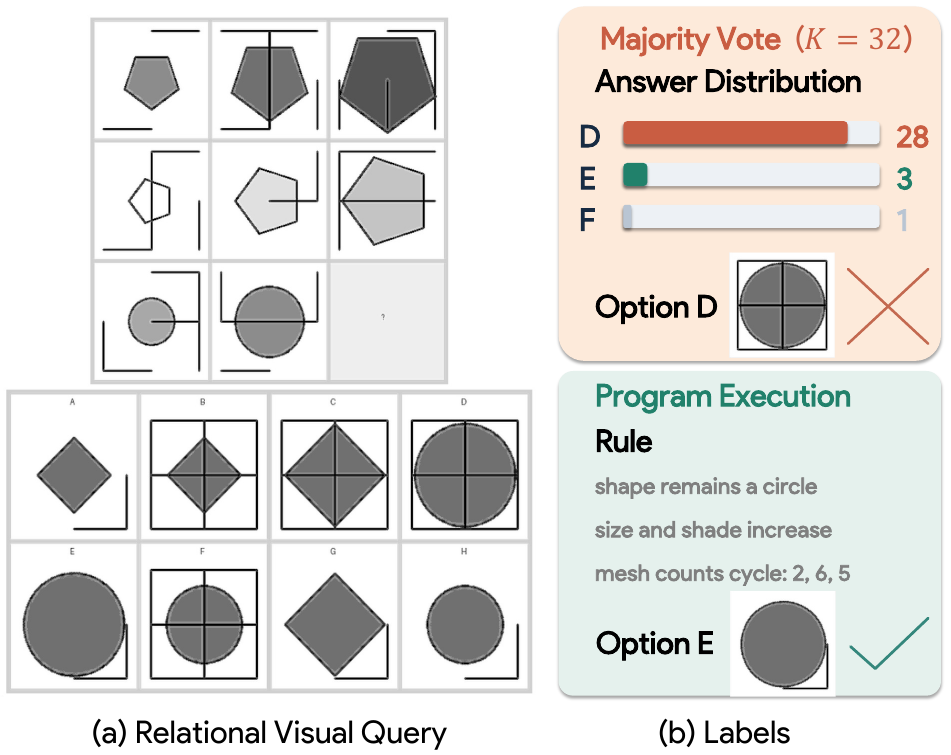}
    \end{center}
    \vspace{-4mm}
    \caption{\textbf{A qualitative visualization of an image-first voting failure resolved by rule-first execution.} Best viewed in color.}
    \label{fig:wrong_consensus_case}
    \vspace{0mm}
\end{figure}

RuleZero computes the reference label $y^*$ from the executable program before rendering $\mathcal{T}=\mathcal{E}(p;z)=(s,q,y^*)$, which supplies the verifier and Solver reward. We ablate this rule-first choice against the image-first (conditioned) alternative in Fig.~\ref{fig:comparision}, which label tasks by majority voting over Solver responses. On the $100$ relational tasks validated by human, the rule-first label is the program output $y^*$, whereas the image-first label is the majority of $K$ Qwen3.5-9B responses. Fig.~\ref{fig:majority_vote_error_curve} shows that increasing $K$ from $1$ to $32$ changes image-first error only from $68\%$ to $65\%$. Even at its lowest observed error, $59\%$ at $K{=}4$, image-first labeling remains $56\%$ worse than rule-first execution, whose error is $3\%$ against the same judgments.
Furthermore, Fig.~\ref{fig:wrong_consensus_case} illustrates the source of this gap: in this case, image-first voting selects D in $28$ of $32$ responses, whereas rule-first execution selects E, the only option with the required two mesh segments. This diagnostic shows that reliable label generation requires \textit{end-to-end executable logic}, rather than relying solely on the model's perceptual capability.

\begin{table*}[t]
    \centering
    \small
    \setlength{\tabcolsep}{10pt}
    \renewcommand{\arraystretch}{1.18}
    \caption{\textbf{Comparison of different generation rewards on Qwen3.5 9B.}}
    \label{tab:reward_auracy_ablation}
    \begin{tabular}{l|ccccccc}
        \toprule
        \multirow{2}{*}{\textbf{Reward}}
        & \textbf{Visual} & \textbf{Visual} & \textbf{General}
        & \textbf{Foundational} & \textbf{Spatial} & \textbf{Code}
        & \multirow{2}{*}{\textbf{Overall}} \\
        & \textbf{Logic} & \textbf{Math} & \textbf{Visual}
        & \textbf{Perception} & \textbf{Intelligence} & \textbf{Generation}
        & \\
        \midrule
        Baseline
        & 49.1 & 61.0 & 67.7 & 30.3 & 48.0 & 69.7 & 54.3 \\
        \midrule
        $1-\mathrm{a}$ (AbsoluteZero)
        & 51.0 & 63.7 & 70.6 & 32.1 & 49.7 & 71.9 & 56.5 \\
        $4\mathrm{a}\left[1-\mathrm{a}\right]$ (Visplay)
        & 52.1 & 64.3 & 70.8 & 32.9 & 50.5 & 72.2 & 57.1 \\
        $4a^{\mathrm{v}}\left[a^{\mathrm{t}}-a^{\mathrm{v}}\right]$ (Ours)
        & \textbf{53.5} & \textbf{65.0} & \textbf{72.0}
        & \textbf{34.4} & \textbf{52.1} & \textbf{73.5} & \textbf{58.4} \\
        \bottomrule
    \end{tabular}
\end{table*}
\subsection{Analysis of the Visual Bridging Reward}
\label{sec:visual_bridging_analysis}

We first investigate whether our Visual Bridging Reward provides a benefit by comparing three reward formulations while keeping all other settings unchanged. The difficulty reward used in AZR~\cite{zhao2026absolute}, $1-\mathrm{a}$, increases as accuracy decreases and assigns its highest reward to tasks that the Solver hardly answers correctly. The reward used in VisPlay~\cite{he2026visplay}, $4\mathrm{a}\left[1-\mathrm{a}\right]$, is zero for both fully unsolved and fully mastered tasks and reaches its maximum at $\mathrm{a}=0.5$. The third is our Visual Bridging Reward, defined in Eq.~\eqref{eq:bridging_reward}. Although the VisPlay reward corresponds to its $a^{\mathrm{t}}=1$ special case, our reward additionally accounts for the modality gap. The comparison results are presented in Tab~\ref{tab:reward_auracy_ablation}. Compared to VisPlay~\cite{he2026visplay}, our reward targets modality gaps to address visual weaknesses, improving generalization to visual logical reasoning. In contrast, overly difficult tasks of AZR~\cite{zhao2026absolute} may produce all-wrong rollout groups, yielding zero GRPO advantages under binary correctness rewards.

\begin{figure}
    \begin{center}
        \includegraphics[width=\linewidth]{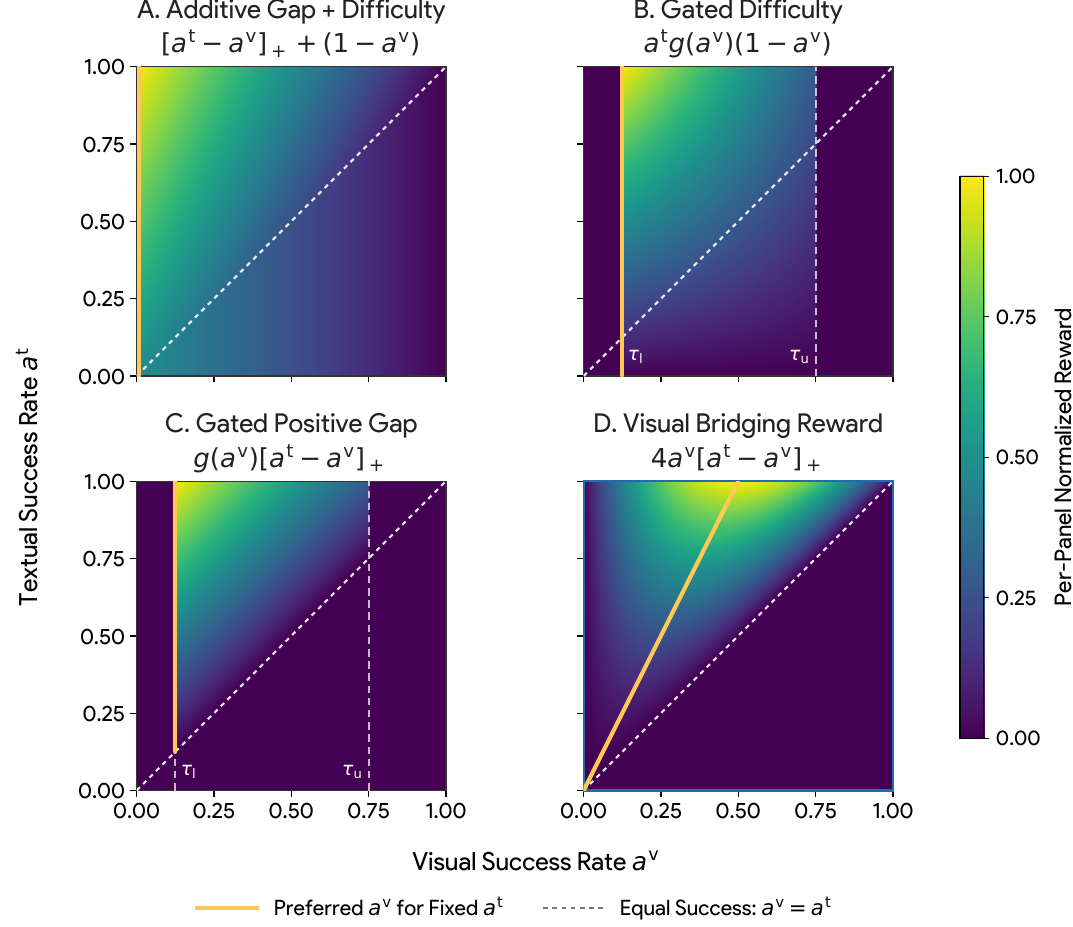}
    \end{center}
    \vspace{-4mm}
    \caption{\textbf{Analytical comparison of task-generation rewards.}
    Gold curves mark the preferred $a^{\mathrm{v}}$ for each fixed $a^{\mathrm{t}}$, while the white diagonal marks equal success.}
    \label{fig:visual_bridging_reward_analysis}
    \vspace{-4mm}
\end{figure}

Fig.~\ref{fig:visual_bridging_reward_analysis} further illustrates our reward behavior beyond the $a^{\mathrm{t}}=1$ slice. The rewards in panels (a)--(c) peak at $a^{\mathrm{v}}=0$ or the lower gate, favoring the hardest admissible tasks. In contrast, for fixed $a^{\mathrm{t}}$ and $0<a^{\mathrm{v}}<a^{\mathrm{t}}$, our reward can be written as $r_{\mathrm{VB}}=(a^{\mathrm{t}})^2-4(a^{\mathrm{v}}-a^{\mathrm{t}}/2)^2$, with an interior maximum at $a^{\mathrm{v}}=a^{\mathrm{t}}/2$. It therefore rewards both a positive modality gap and successful visual trajectories, balancing challenge with learnability.

\subsection{Analysis on Synthesizer Evolution}
\label{sec:Synthesizer_coevolution_analysis}

To examine whether self-improvement requires the Synthesizer to evolve alongside the Solver, we compare frozen and evolving Synthesizers on Qwen3.5 9B. The frozen variant uses the initial Synthesizer $\pi_{\theta_0}^{\mathrm{G}}$ in every round, whereas RuleZero uses the current Synthesizer $\pi_{\theta_t}^{\mathrm{G}}$. Both variants retain the same Proposer and Solver update schedules.

\begin{table}[t]
    \centering
    \small
    \setlength{\tabcolsep}{7.5pt}
    \renewcommand{\arraystretch}{1.15}
    \caption{\textbf{Effect of Synthesizer evolution on Qwen3.5 9B.}
    Visual Math averages WeMath, MathVerse, and MathVista. Code averages HumanEvalPlus, MBPPPlus, and LiveCodeBench v5.}
    \label{tab:frozen_Synthesizer_ablation}
    \begin{tabular}{@{}lcc@{}}
        \toprule
        \textbf{Training configuration} & \textbf{Visual Math} & \textbf{Code} \\
        \midrule
        Base model & 61.0 & 69.7 \\
        Frozen Synthesizer $\pi_{\theta_0}^{\mathrm{G}}$ & 63.1 & 70.6 \\
        Co-evolved Synthesizer $\pi_{\theta_t}^{\mathrm{G}}$ (Ours) & \textbf{65.0} & \textbf{73.5} \\
        \bottomrule
    \end{tabular}
\end{table}

As shown in Tab.~\ref{tab:frozen_Synthesizer_ablation}, freezing the Synthesizer lowers Visual Math performance from $65.0$ to $63.1$, suggesting that tasks generated without an advanced Synthesizer may not keep pace with the evolving Solver. In addition, code generation performance drops more sharply, from $73.5$ to $70.6$, suggesting that involving the Synthesizer in self-improvement helps the model develop programming skills. These results support co-evolving the Synthesizer and Solver rather than improving the Solver alone.

\section{Conclusion}
\label{sec:conclusion}

In this work, we presented RuleZero, a rule-first framework for self-improving visual reasoning without pre-collected images or pseudo-labels. Its Proposer, Synthesizer, and Solver co-evolve through executable tasks whose programs jointly render images and compute verified labels. Modality Mirror Views and the Visual Bridging Reward further target tasks that are textually solvable but visually challenging. Across six capability domains, RuleZero consistently improves its base models and transfers beyond its generated task families to spatial intelligence, mathematics, and code. Analyses confirm reliable program-derived supervision and stable iterative improvement, highlighting rule-first generation as an effective path toward RSI training for VLM.

\section*{LLM Usage Statement}
The authors used \textbf{GPT-5.6-Sol} during this work for the following purposes: (1) refining and polishing the manuscript text; and (2) assisting in developing training code for the experiments. All AI-generated content and code were reviewed, verified, and revised by the authors.

{
    \small
    \bibliographystyle{ieeenat_fullname}
    \bibliography{main}
}

\clearpage
\setcounter{page}{1}
\maketitlesupplementary

\setcounter{section}{0}
\renewcommand{\thesection}{\Alph{section}}

\addtocontents{toc}{\protect\setcounter{tocdepth}{2}}
\tableofcontents

\section{Visual Reasoning Tasks}
\label{app:task_details}

For a task family $f$, the Synthesizer generates a program $p$. Given a seed $z$, a trusted executor materializes
\begin{equation}
    \mathcal{E}_{f}(p;z)
    =\left(s,\ q,\ y^*\right),
    \label{eq:task_materialization}
\end{equation}
where $s$ is the family-specific visual context, $q$ is the query, and $y^*$ is the \textbf{program-computed label}. For Logical and Geometric tasks, $s$ contains three labeled demonstrations. For Relational tasks, it contains the eight observed matrix panels and eight candidate choices. The Solver observes $(s,q)$ but not $y^*$. In all three families, we describe the task definition, seeded variables, label computation, and verification in the same order. Programs are statically inspected, executed in isolation, verified on held-out seeds, and deduplicated by program code, syntax, behavior, and family.

\subsection{Logical Family}
\label{app:logical_tasks}

\paragraph{Definition.}
A Logical instance is an ARC-style~\cite{chollet2025arc} transformation over grids. The visible task contains three pairs $(X_1,Y_1),(X_2,Y_2),(X_3,Y_3)$ and a query $X_4$, whose reference answer is the complete grid $Y_4$. Programs compose operations over connected components, like translations, reflections, recoloring, cropping, ray casting, and collisions.

\paragraph{Random variables.}
For seed $z_i$, the program samples $X_i\in\{0,\ldots,9\}^{h_i\times w_i}$ and deterministically computes $Y_i=T_p(X_i)$. Input and output dimensions lie in $[1,30]$ and need not be equal. Seeded variables include dimensions, palettes, object sizes and positions, and distractors.

\paragraph{Label computation.}
The trusted query label is $y^*=T_p(X_4)$, obtained by executing \texttt{main} on the query input. It is serialized with the bijection $0\mapsto\texttt{.}$ and $1,\ldots,9\mapsto\texttt{A},\ldots,\texttt{I}$. Solver correctness requires an exact match to the final valid symbolic JSON grid in the boxed response.

\paragraph{Verification.}
The checker rejects imports, file access, and private attributes. It requires at least six distinct inputs, two distinct outputs, and six non-identity transformations among the generated pairs. Every output must contain at least one nonzero cell. The query transformation must be non-identity, the four generated outputs cannot all be single-color, and at least three must be distinct.

\subsection{Relational Family}
\label{app:relational_tasks}

\paragraph{Definition.}
A Relational instance is a RAVEN-style~\cite{malkinski2024ai} $3\times3$ matrix with the bottom-right panel missing and eight answer panels labeled A--H. Its executable specification is
\begin{equation}
    \rho=(c,\{r_{k,a}\},r_{\mathrm{mesh}},A_{\mathrm{dist}}),
    \label{eq:raven_spec}
\end{equation}
where $c$ is one of seven configurations: center-single, distribute-four, distribute-nine, left-right, up-down, in-out, or out-center-single. Depending on $c$, the renderer samples ordinary components, while $r_{k,a}$ governs their position, type, size, or color. A progression step lies in $\{-2,-1,1,2\}$, and an arithmetic direction lies in $\{-1,1\}$.

\paragraph{Random variables.}
Given a seed, the renderer instantiates object positions, types, sizes, and colors, together with panel layouts, mesh geometry, and candidate permutation.

\paragraph{Label computation.}
Let $m_j$ be the number of modified governed attributes in candidate $j$. The label is the shuffled index $j^*$ satisfying $m_{j^*}=0$ and $m_j>0$ for every $j\neq j^*$, converted to A--H. Independent rule checks over all candidates must recover the same unique index $j^*$.

\paragraph{Verification.}
The checker validates component counts, attribute--rule compatibility, rule parameters, the non-constant mesh constraint, and distractor legality. It further requires eight visually distinct candidates, a unique unmodified candidate, deterministic rerendering at the visible seed, distinct task hashes across four validation seeds, and at least two answer positions across those seeds.

\begin{table*}[t]
    \centering
    \renewcommand\arraystretch{1.4}
    \setlength\tabcolsep{7mm}
    \small
    \caption{\textbf{Self-generated training data of RuleZero in the Qwen3.5 9B run}.
    ``Available'' means the number of verified tasks.}
    \label{tab:generated_training_data}
    \begin{tabular}{l| c c c | c | c}
        \toprule
        \multirow{2}{*}{\textbf{Round}} &
        \multicolumn{3}{c|}{\textbf{Available}} &
        \multirow{2}{*}{\textbf{Selected per family}} &
        \multirow{2}{*}{\textbf{Total}} \\
        \cmidrule(lr){2-4}
        & Logical & Relational & Geometric & & \\
        \midrule
        1 & 424 & 731 & 728 & 424 & 1,272 \\
        2 & 445 & 527 & 395 & 395 & 1,185 \\
        3 & 491 & 548 & 247 & 247 & 741 \\
        \bottomrule
    \end{tabular}
\end{table*}

\subsection{Geometric Family}
\label{app:geometric_tasks}

\paragraph{Definition.}
Geometric instances are derived from DynaMath~\cite{zou2025dynamath} and cover geometry diagrams, bar charts, and coordinate graphs. A program returns
\begin{equation}
    \gamma=(t,r,\alpha,\beta,b,c,\ell), \qquad
    y_i=\alpha\,\phi_r(v_i)+\beta,
    \label{eq:dynamath_spec}
\end{equation}
where $t$ is the topic, $r$ the visual metric, $v_i$ the seeded scene, $\phi_r$ the trusted metric function, and $(\alpha,\beta)$ a hidden affine rule. The eleven metrics are rectangle area, rectangle perimeter, triangle area, and right-triangle hypotenuse for geometry; four-bar sum, range, maximum, and mean for charts; and line slope, intercept, and value at the marked abscissa for functions.

\paragraph{Random variables.}
The specification uses $\alpha\in\{-3,-2,-1,1,2,3\}$ and $\beta\in[-12,12]\cap\mathbb{Z}$. The value band $b\in\{\text{small},\text{medium},\text{large}\}$ corresponds to $[2,7]$, $[4,12]$, and $[8,18]$; the palette is chosen from blue, green, orange, and purple; and the layout is plain or grid-based. Geometry scenes sample dimensions or a scaled Pythagorean triple. Chart scenes sample four integer heights, with an integrality constraint for the mean. Function scenes sample a nonzero slope from $\{-4,\ldots,-1,1,\ldots,4\}$, an intercept in $[-4,4]$, and a visible marked point.

\paragraph{Label computation.}
For each scene, the trusted renderer computes $m_i=\phi_r(v_i)$ and then $y_i=\alpha m_i+\beta$. It materializes three demonstrations with their labels and one unlabeled query whose reference is $y^*=\alpha\phi_r(v_4)+\beta$. Solver correctness requires the exact integer $y^*$ in a boxed response. The conventional quantity associated with a diagram is irrelevant unless selected by $r$.

\paragraph{Verification.}
Four validation seeds must preserve the complete rule family, while repeated execution at one seed must reproduce the same specification and bundle hash. Across seeds, bundle hashes must be distinct and query labels must take at least two values. Within each bundle, all four images and labels must be distinct.

\section{Implementation Details}

\label{app:training_details}

For each vision-language model, a single trainable policy is shared across the Proposer, Synthesizer, and Solver, with their respective behaviors induced by role-specific instructions and trajectories. A frozen copy of the initial checkpoint is used for KL regularization. Training consists of three rounds of $12$ global steps ($36$ steps in total), and shared-policy checkpoints are saved at steps $12$, $24$, and $36$.

At the beginning of each round, the policy generates $4{,}000$ candidates for each of the Logical, Relational, and Geometric task families. After program verification, the Solver attempts each task $8$ times. Tasks that are solved between one and six times are retained and balanced across the three families. The first step of each round leverages both Proposer/Synthesizer and Solver trajectories for efficiency. Table~\ref{tab:generated_training_data} reports the resulting training data for Qwen3.5 9B.

Table~\ref{tab:training_hyperparameters} summarizes the full configurations. All models share the same data, GRPO objective, learning rate, batch sizes, and schedule. Qwen3.5 is implemented with Megatron-Core. All runs are conducted on $32$ NVIDIA A100-SXM4-80GB GPUs. The Qwen3.5 models~\cite{qwen3.5} use Transformers~$4.57.6$ and vLLM~$0.17.0$.

Notably, the performance does not necessarily improve monotonically with model size. In Table~\ref{tab:evaluation_results}, Qwen3.5 27B scores lower than Qwen3.5 4B on LogicVista and DA-2K. This ordering is already present in the base checkpoints, before RuleZero training. \textit{Non-monotonic performance across scales is also observed in the official Qwen3.5 results}~\cite{qwen3.5}. A lower 27B score alone therefore does not indicate an evaluation or reporting error. We assess RuleZero's gains relative to the corresponding base model at each scale.

\begin{table}[ht]
    \centering
    \renewcommand\arraystretch{1.4}
    \setlength\tabcolsep{11mm}
    \small
    \caption{\textbf{Wall-clock time of RuleZero in the Qwen3.5 9B run}.}
    \label{tab:training_runtime}
    \begin{tabular}{l r}
        \toprule
        \textbf{Round} & \textbf{Time (hours)} \\
        \midrule
        $1$ & $7.4$ \\
        $2$ & $5.2$ \\
        $3$ & $3.9$ \\
        \midrule
        \textbf{Total} & $16.5$ \\
        \bottomrule
    \end{tabular}
\end{table}

\begin{table*}[t]
    \centering
    \small
    \caption{
    \textbf{Training configurations of RuleZero across various models.}}
    \vspace{1mm}
    \setlength{\tabcolsep}{12pt}
    \renewcommand{\arraystretch}{1.18}
    \begin{tabular}{ll|ccc}
        \toprule
        & \textbf{Backbone}
        & \textbf{Qwen3.5-4B}
        & \textbf{Qwen3.5-9B}
        & \textbf{Qwen3.5-27B} \\
        \cmidrule(l){1-2} \cmidrule(l){3-5}

        \multirow{8}{*}{\rotatebox[origin=c]{90}{\small \textit{Data}}}
        & \textbf{Task families}
        & \multicolumn{3}{c}{Logical, Relational, and Geometric} \\

        & \#Candidate budget
        & \multicolumn{3}{c}{$4{,}000$ per family per round} \\

        & \#Mixture ratio
        & \multicolumn{3}{c}{$1{:}1{:}1$} \\

        & \#Proposer/Synthesizer trajectory budget
        & \multicolumn{3}{c}{$512$} \\

        & \#Solver trials per task
        & \multicolumn{3}{c}{$8$} \\

        & \#Max. prompt length
        & \multicolumn{3}{c}{$16{,}384$} \\
        
        & \#Max. response length
        & \multicolumn{3}{c}{$49{,}152$} \\
        
        & \#Max. sequence length
        & \multicolumn{3}{c}{$65{,}536$} \\

        \midrule

        \multirow{4}{*}{\rotatebox[origin=c]{90}{\small \textit{Model}}}
        & \textbf{Trainable}
        & \multicolumn{3}{c}{Full model} \\

        & \#Parameter scale
        & $4\mathrm{B}$ & $9\mathrm{B}$ & $27\mathrm{B}$ \\

        & \textbf{Training backend}
        & \multicolumn{3}{c}{Megatron} \\

        & \#Tensor parallel size
        & \multicolumn{3}{c}{$4$} \\

        \midrule

        \multirow{13}{*}{\rotatebox[origin=c]{90}{\small \textit{Optimization}}}
        & \textbf{Algorithm}
        & \multicolumn{3}{c}{GRPO} \\

        & \textbf{Optimizer}
        & Adam & Adam & Adam \\

        & \#Adam $\beta_1$
        & \multicolumn{3}{c}{$0.9$} \\

        & \#Adam $\beta_2$
        & \multicolumn{3}{c}{$0.999$} \\

        & \#Weight decay
        & \multicolumn{3}{c}{$0.01$} \\

        & \textbf{LR schedule}
        & \multicolumn{3}{c}{Constant} \\

        & \#Learning rate
        & \multicolumn{3}{c}{$1\times10^{-6}$} \\

        & \textbf{KL loss type}
        & \multicolumn{3}{c}{Low-variance KL} \\

        & \#KL coefficient
        & \multicolumn{3}{c}{$0.01$} \\

        & \textbf{Role loss weights}
        & \multicolumn{3}{c}{Role-specific} \\

        & \#Proposer loss weight
        & \multicolumn{3}{c}{$1$} \\

        & \#Synthesizer loss weight
        & \multicolumn{3}{c}{$2$} \\

        \midrule

        \multirow{6}{*}{\rotatebox[origin=c]{90}{\small \textit{Schedule}}}
        & \textbf{Rounds}
        & \multicolumn{3}{c}{$3$} \\

        & \#Steps per round
        & \multicolumn{3}{c}{$12$} \\

        & \#Total global steps
        & \multicolumn{3}{c}{$36$} \\

        & \textbf{Training batch size}
        & \multicolumn{3}{c}{$64$ prompts} \\

        & \#PPO mini-batch size
        & \multicolumn{3}{c}{$32$} \\

        & \#Micro-batch size per GPU
        & \multicolumn{3}{c}{$1$} \\

        \midrule

        \multirow{7}{*}{\rotatebox[origin=c]{90}{\small \textit{Rollout}}}
        & \textbf{Engine}
        & \multicolumn{3}{c}{vLLM} \\

        & \#Tensor parallel size
        & $1$ & $1$ & $2$ \\

        & \textbf{Sampling}
        & \multicolumn{3}{c}{Stochastic} \\

        & \#Temperature
        & $1.0$ & $1.0$ & $1.0$ \\

        & \#Top-$p$
        & $1.0$ & $1.0$ & $1.0$ \\

        & \#Top-$k$
        & $-1$ & $-1$ & $-1$ \\

        & \#Repetition penalty
        & $1.0$ & $1.0$ & $1.0$ \\

        \midrule

        \multirow{4}{*}{\rotatebox[origin=c]{90}{\small \textit{Hardware}}}
        & \textbf{Accelerator}
        & \multicolumn{3}{c}{NVIDIA A100-SXM4-80GB} \\

        & \#Nodes
        & \multicolumn{3}{c}{$4$} \\

        & \#GPUs per node
        & \multicolumn{3}{c}{$8$} \\

        & \#Total GPUs
        & \multicolumn{3}{c}{$32$} \\

        \bottomrule
    \end{tabular}
    \label{tab:training_hyperparameters}
\end{table*}

\section{Training Time}

\label{app:training_time}

We report the wall-clock cost of RuleZero using Qwen3.5-9B \cite{qwen3.5} as a representative example. The complete three-round run required $16.5$ hours from initialization through final validation. Table~\ref{tab:training_runtime} provides a per-round breakdown, using the step-$12$ and step-$24$ checkpoints as round boundaries. Later rounds were faster because the increasingly capable Solver solved more generated tasks, \textit{leaving fewer sufficiently difficult tasks after difficulty filtering}.

\section{Training Algorithm}
\label{app:training_algorithm}

Algorithm~\ref{alg:rulezero_training} summarizes the RuleZero training loop. At each round, the shared policy proposes rules and synthesizes executable programs. Each validated program yields a task with a program-computed answer and paired textual and visual views. Solver success on these views determines the Visual Bridging Reward; invalid programs receive a reward of $-1$. Each Proposer trajectory receives the mean reward of its child programs, including invalid ones.

For Solver training, we retain tasks whose visual success rate lies in an admissible interval $\mathcal{I}\subset(0,1)$ and balance them across task families. In our experiments, $K=8$ and $\mathcal{I}=[1/8,6/8]$, retaining tasks solved one to six times (Sec.~\ref{app:training_details}). All visual responses to selected tasks, both correct and incorrect, contribute to training; textual responses are used only to evaluate task generation. GRPO updates the shared policy first on Proposer and Synthesizer trajectories, then on Solver trajectories collected before either update. Validated tasks and their measured success rates are added to memory to guide the next round.

\suppressfloats[t]
\newcounter{rulezeroalgorithm}
\begin{figure}[t]
\centering
\begin{minipage}{\columnwidth}
\footnotesize
\setlength{\tabcolsep}{0pt}
\renewcommand{\arraystretch}{1.3}
\newcommand{\rzindent}[1]{\hangindent=#1em\hangafter=1\hspace*{#1em}}
\refstepcounter{rulezeroalgorithm}
\label{alg:rulezero_training}
\hrule height 0.8pt
\vspace{0.7mm}
\noindent\textbf{Algorithm \therulezeroalgorithm}\quad RuleZero Training
\vspace{0.7mm}
\hrule height 0.4pt
\vspace{0.7mm}
\begin{tabular}{@{}r@{\hspace{0.6em}}>{\raggedright\arraybackslash}p{\dimexpr\linewidth-1.8em\relax}@{}}
    \multicolumn{2}{@{}>{\raggedright\arraybackslash}p{\linewidth}@{}}{\textbf{Input:} Initial policy $\pi_{\theta_0}$; families $\mathbb{F}$; rounds $T$; trials per view $K$; admissible success interval $\mathcal{I}$.} \\
    \multicolumn{2}{@{}>{\raggedright\arraybackslash}p{\linewidth}@{}}{\textbf{Output:} Trained policy $\pi_{\theta_T}$.} \\
    1 & Initialize task memory $\mathcal{M}_0\leftarrow\varnothing$; \\
    2 & \textbf{for} each round $t=0,\ldots,T-1$ \textbf{do} \\
    3 & \rzindent{0.7}Initialize candidate pool $\mathcal{C}_t\leftarrow\varnothing$ and trajectory buffers $\tau_t^{\mathrm{P}},\tau_t^{\mathrm{G}}\leftarrow\varnothing$; \\
    4 & \rzindent{0.7}\textbf{for} each family $f\in\mathbb{F}$ \textbf{do} \\
    5 & \rzindent{1.4}Sample plans $\rho\sim\pi_{\theta_t}^{\mathrm{P}}(\cdot\mid f,\mathcal{M}_t)$ and child programs $p\sim\pi_{\theta_t}^{\mathrm{G}}(\cdot\mid\rho)$; \\
    6 & \rzindent{1.4}\textbf{for} each $(\rho,p)$ \textbf{do} \\
    7 & \rzindent{2.1}Draw seed $z$; initialize $r_{\mathrm{G}}(p)\leftarrow-1$; \\
    8 & \rzindent{2.1}\textbf{if} $v_{\mathrm{val}}(p,z;f,\mathcal{M}_t)=1$ \textbf{then} \\
    9 & \rzindent{2.8}Materialize $(s,q,y^*)\leftarrow\mathcal{E}(p;z)$ and mirror views $(x^{\mathrm{t}},x^{\mathrm{v}})$; \\
    10 & \rzindent{2.8}Sample $K$ Solver responses per view; compute success rates $a^{\mathrm{t}},a^{\mathrm{v}}$; \\
    11 & \rzindent{2.8}Set $r_{\mathrm{G}}(p)\leftarrow4a^{\mathrm{v}}[a^{\mathrm{t}}-a^{\mathrm{v}}]_+$; \\
    12 & \rzindent{2.8}\textbf{if} $a^{\mathrm{v}}\in\mathcal{I}$ \textbf{then} \\
    13 & \rzindent{3.5}Add the task and all visual responses to $\mathcal{C}_t$, with rewards $r_{\mathrm{S}}(\hat y_k^{\mathrm{v}})=\nu(\hat y_k^{\mathrm{v}},y^*)$; \\
    14 & \rzindent{2.8}\textbf{end if} \\
    15 & \rzindent{2.1}\textbf{end if} \\
    16 & \rzindent{2.1}Append the Synthesizer trajectory and $r_{\mathrm{G}}(p)$ to $\tau_t^{\mathrm{G}}$; \\
    17 & \rzindent{1.4}\textbf{end for} \\
    18 & \rzindent{1.4}Set each $r_{\mathrm{P}}(\rho)$ to its mean child reward; append Proposer trajectories and rewards to $\tau_t^{\mathrm{P}}$; \\
    19 & \rzindent{0.7}\textbf{end for} \\
    20 & \rzindent{0.7}Balance $\mathcal{C}_t$ across families to form $\mathcal{D}_t$; collect its visual trajectories as $\tau_t^{\mathrm{S}}$; \\
    21 & \rzindent{0.7}Update $\theta_t\to\theta_{t+\frac12}$ by GRPO on $\tau_t^{\mathrm{P}},\tau_t^{\mathrm{G}}$; \\
    22 & \rzindent{0.7}Update $\theta_{t+\frac12}\to\theta_{t+1}$ by GRPO on $\tau_t^{\mathrm{S}}$; \\
    23 & \rzindent{0.7}Update $\mathcal{M}_{t+1}$ with all validated tasks and their measured success rates; \\
    24 & \textbf{end for}
\end{tabular}
\vspace{0.7mm}
\hrule height 0.8pt
\end{minipage}
\end{figure}

\section{Prompt Templates}
\label{app:prompt_templates}

RuleZero conditions its shared policy on role-specific prompts for the Proposer, Synthesizer, and Solver. The condensed templates below summarize each role's inputs, constraints, and output format. Bracketed placeholders are filled at runtime with task-specific content, including the applicable domain-specific language (DSL), API, and JSON schema. The Solver receives either a visual task view or its lossless textual mirror; in both cases, the reference answer to the query is withheld. Task-family definitions and verification criteria are provided in Sec.~\ref{app:task_details}.

\begin{figure*}[!htbp]
\centering
\begin{minipage}[t][0.90\textheight][t]{\textwidth}
\centering
\small

\begin{tcolorbox}[colback=white, colframe=black, width=0.9\textwidth,
title=Proposer Prompt Template]

\textbf{System:} You are the Proposer for a \texttt{[TASK FAMILY]} task. Design an implementable rule that yields diverse, non-degenerate instances with a uniquely determined answer. Specify the construction procedure, admissible parameter ranges, and constraints that ensure validity and answer uniqueness. Use the supplied task memory and measured Solver success rates to propose a rule or rule composition distinct from previously validated tasks. Return exactly one JSON object in the required schema, with no additional text.

\textbf{User:} Family specification: \texttt{[FAMILY SPECIFICATION]}. Task memory, including validated rules and measured Solver success rates: \texttt{[TASK MEMORY]}. Required JSON schema: \texttt{[PLAN SCHEMA]}. Include the rule description, construction and diversity plan, validity rationale, and implementation sketch.
\end{tcolorbox}

\vspace{3mm}

\begin{tcolorbox}[colback=white, colframe=black, width=0.9\textwidth,
title=Synthesizer Prompt Template]

\textbf{System:} You are the Synthesizer for a \texttt{[TASK FAMILY]} task. Implement the supplied rule plan using the permitted family-specific DSL and API. Respect the required function signatures, randomness interface, and validity constraints. The resulting program must support deterministic replay for a fixed seed and generate diverse instances across seeds. Trusted execution must derive each reference answer from the rule and sampled configuration. Return exactly one complete fenced Python code block, with no additional text.

\textbf{User:} Rule plan: \texttt{[RULE PLAN]}. DSL, API, and execution contract: \texttt{[FAMILY INTERFACE]}. Implement the plan completely, including its construction, uniqueness, and diversity constraints.
\end{tcolorbox}

\vspace{3mm}

\begin{tcolorbox}[colback=white, colframe=black, width=0.9\textwidth,
title=Solver Prompt Template]

\textbf{System:} You are the Solver for a \texttt{[TASK FAMILY]} task. Infer the underlying rule or relations from the provided context, then answer the query. Base your answer only on the supplied task information. Return only the final answer in the required boxed format, without explanation.

\textbf{User:} Task context (demonstrations, an incomplete matrix with answer choices, or labeled diagrams): \texttt{[TASK VIEW]}. Query: \texttt{[QUERY]}. Required answer format: \texttt{[ANSWER FORMAT]}. Use a boxed symbolic JSON grid for Logical tasks, a boxed letter A--H for Relational tasks, and a boxed integer for Geometric tasks.
\end{tcolorbox}

\end{minipage}
\end{figure*}

\section{Visualization of Generated Tasks}
\label{app:complete_task_examples}

\begin{figure*}[t]
    \begin{center}
        \includegraphics[width=\linewidth]{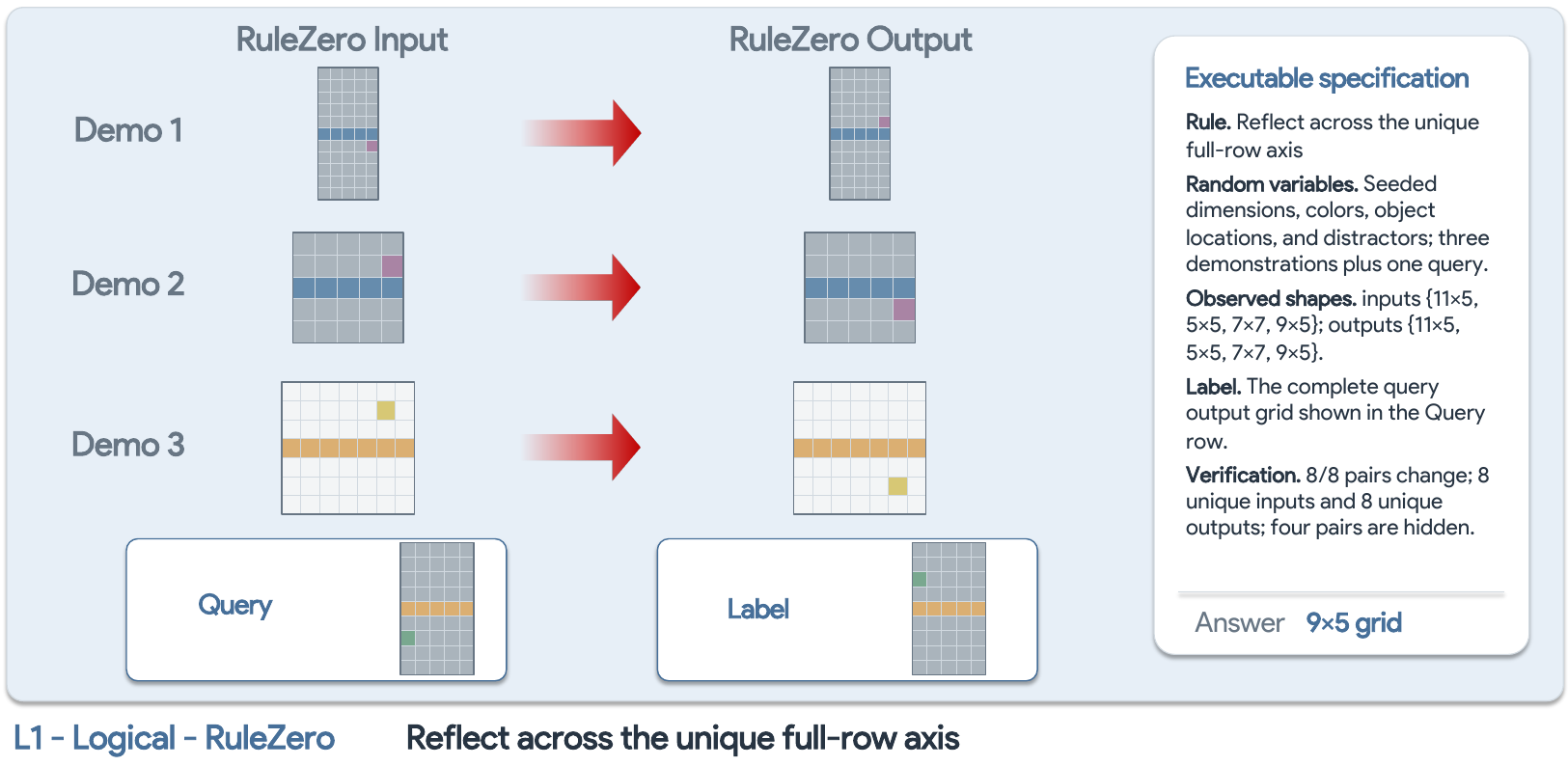}
    \end{center}
    \vspace{-4mm}
    \caption{\textbf{Case 1}, L1 -- Logical -- RuleZero.}
    \label{fig:case_part1}
    \vspace{0mm}
\end{figure*}

\begin{figure*}[t]
    \begin{center}
        \includegraphics[width=\linewidth]{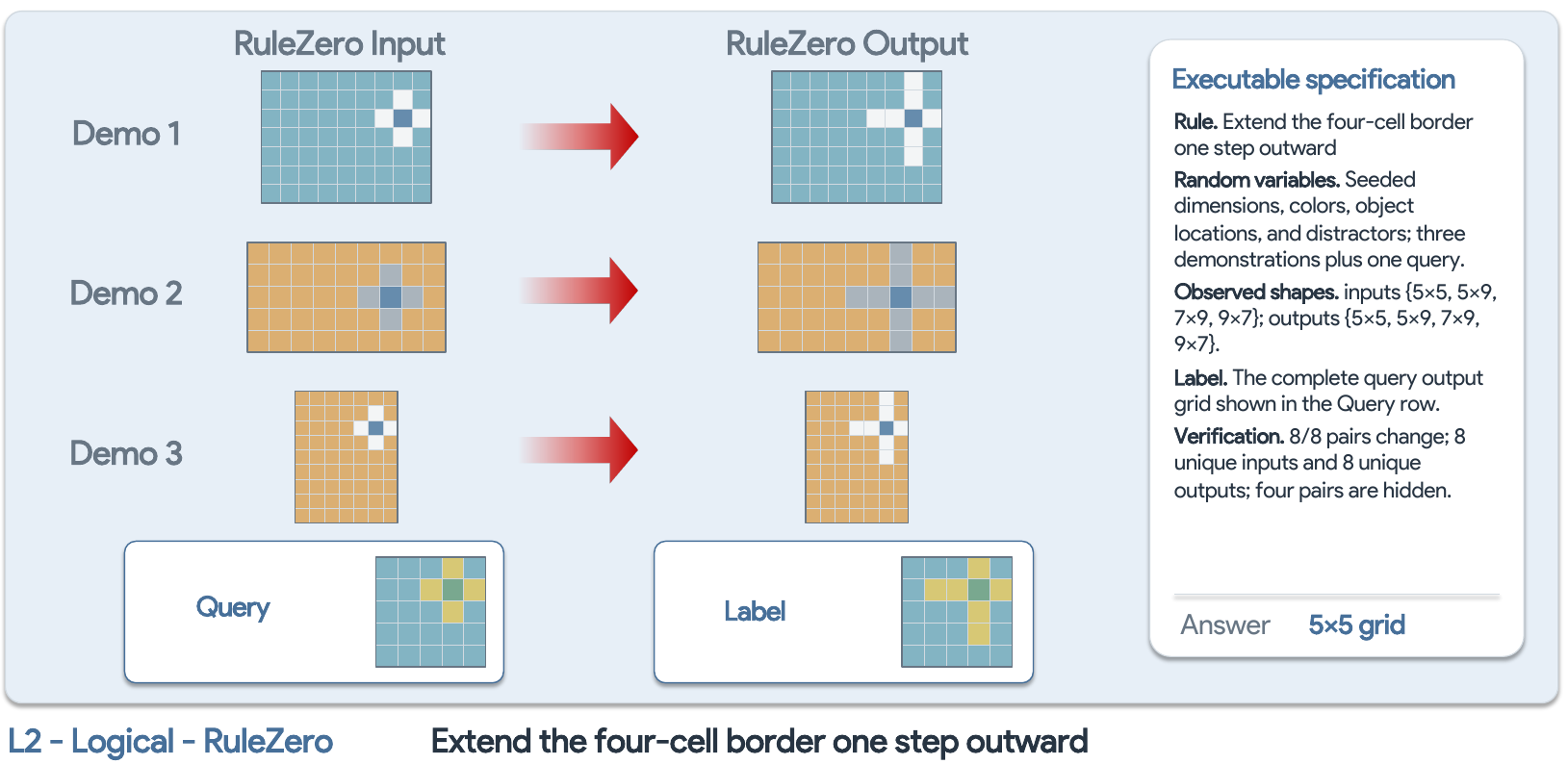}
    \end{center}
    \vspace{-4mm}
    \caption{\textbf{Case 2}, L2 -- Logical -- RuleZero.}
    \label{fig:case_part2}
    \vspace{0mm}
\end{figure*}

\begin{figure*}[t]
    \begin{center}
        \includegraphics[width=\linewidth]{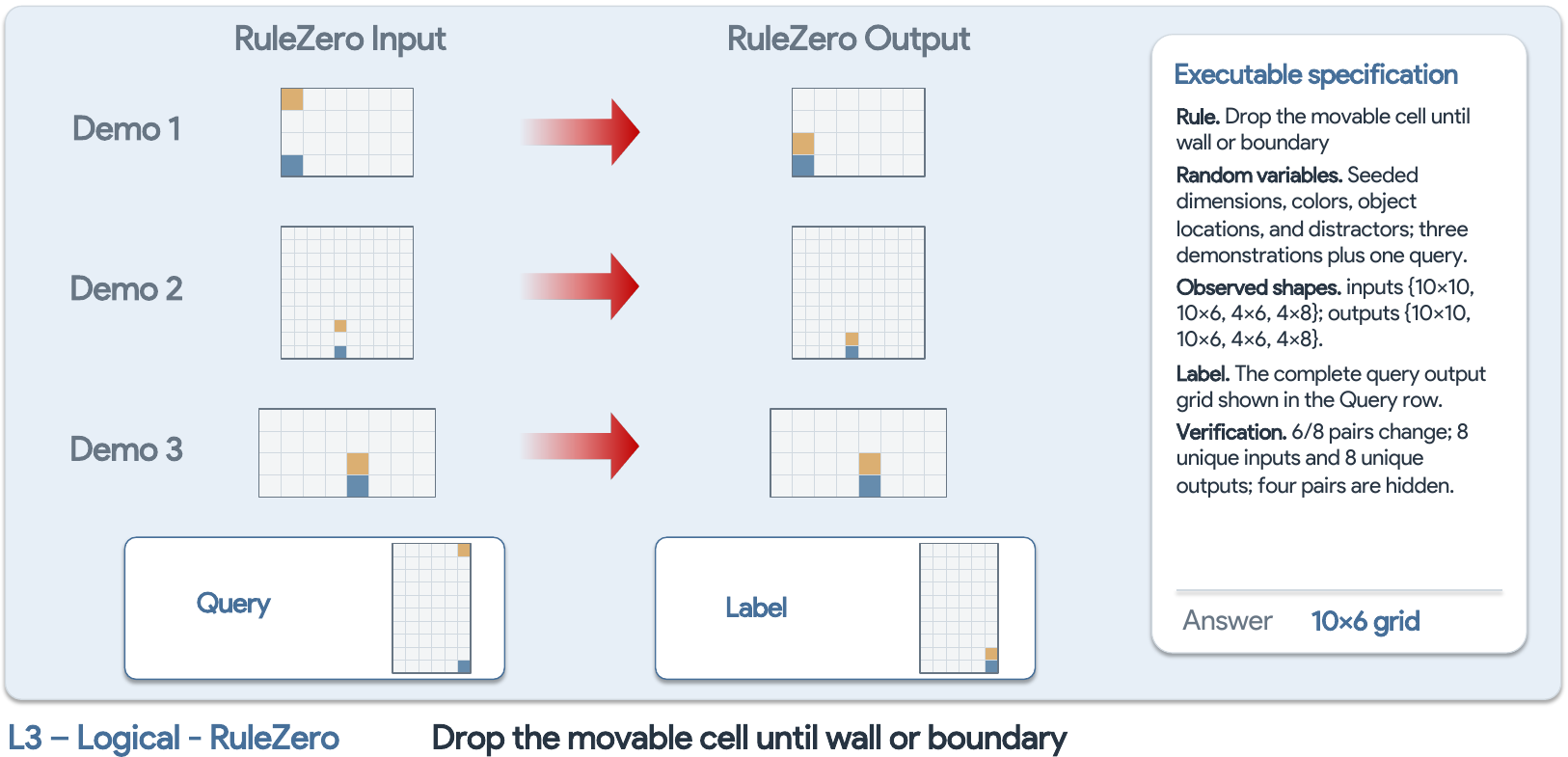}
    \end{center}
    \vspace{-4mm}
    \caption{\textbf{Case 3}, L3 -- Logical -- RuleZero.}
    \label{fig:case_part3}
    \vspace{0mm}
\end{figure*}

\begin{figure*}[t]
    \begin{center}
        \includegraphics[width=\linewidth]{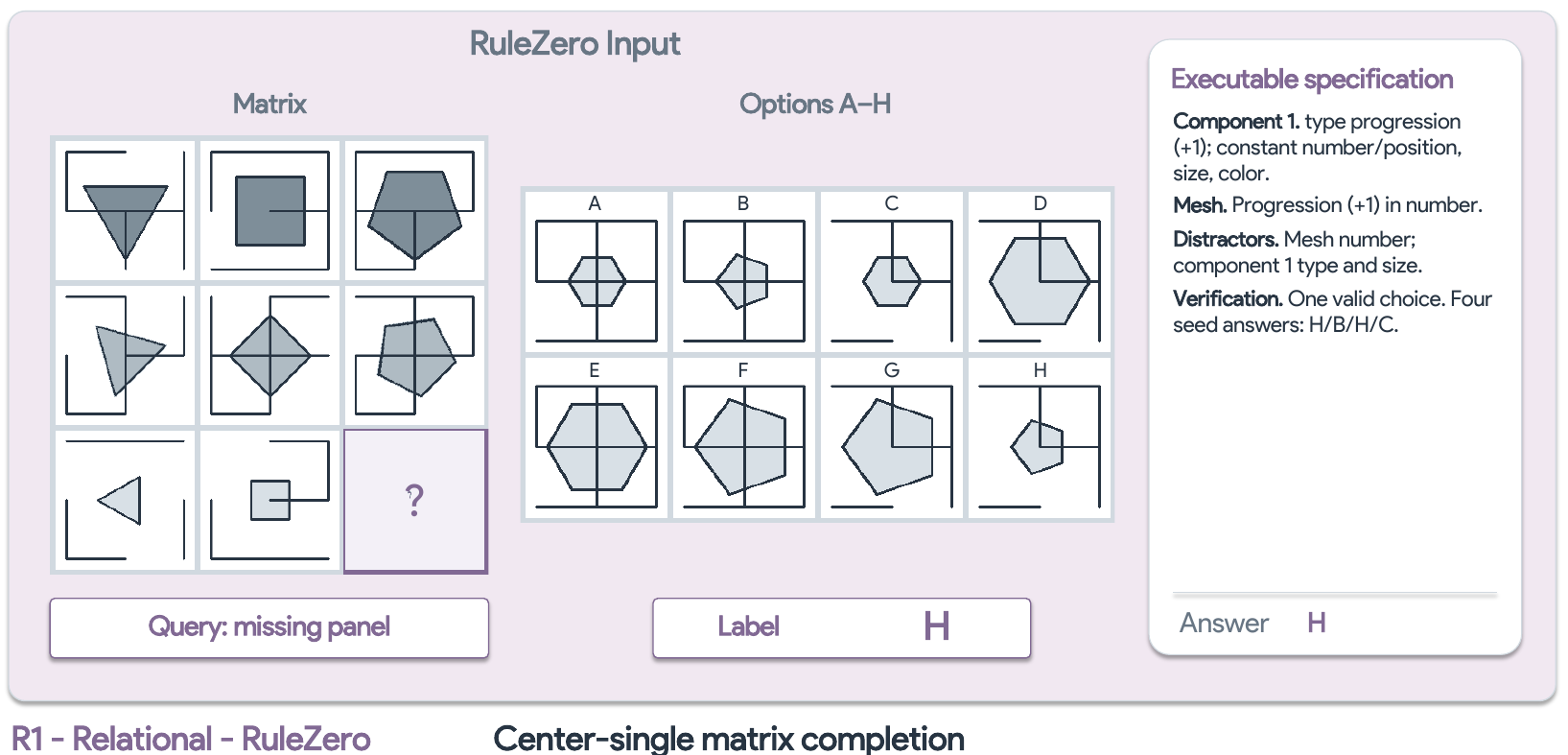}
    \end{center}
    \vspace{-4mm}
    \caption{\textbf{Case 4}, R1 -- Relational -- RuleZero.}
    \label{fig:case_part4}
    \vspace{0mm}
\end{figure*}

\begin{figure*}[t]
    \begin{center}
        \includegraphics[width=\linewidth]{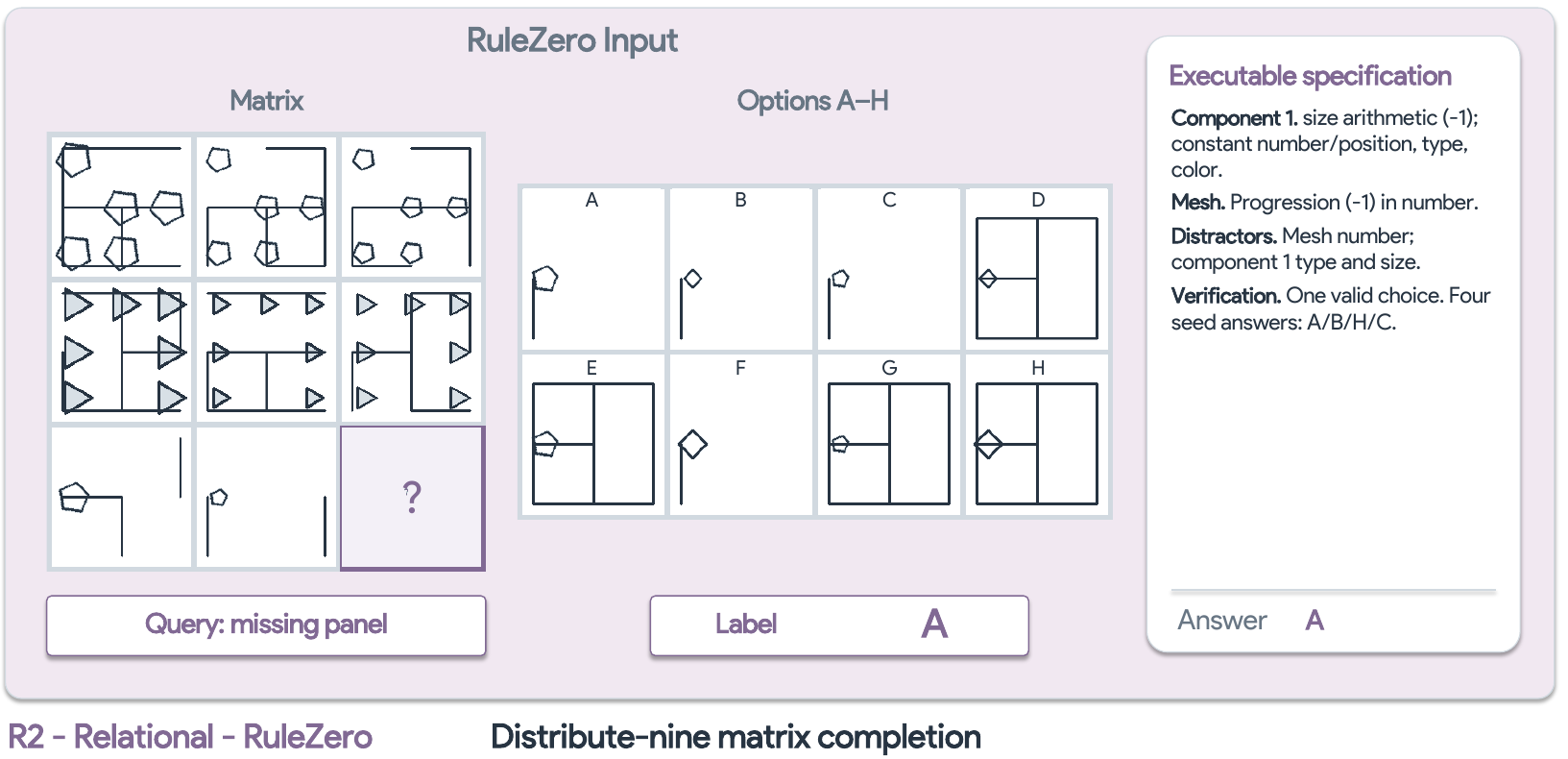}
    \end{center}
    \vspace{-4mm}
    \caption{\textbf{Case 5}, R2 -- Relational -- RuleZero.}
    \label{fig:case_part5}
    \vspace{0mm}
\end{figure*}

\begin{figure*}[t]
    \begin{center}
        \includegraphics[width=\linewidth]{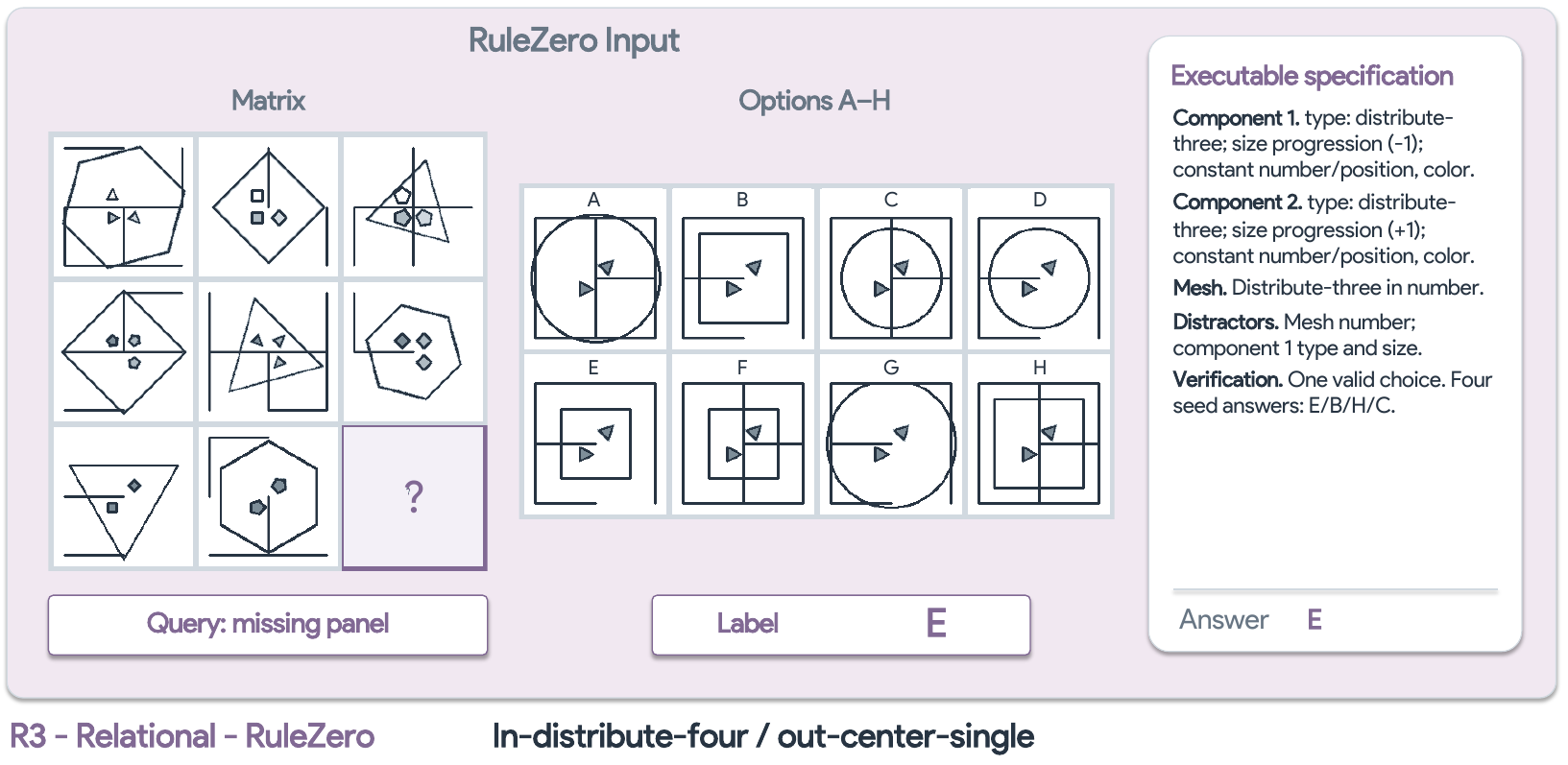}
    \end{center}
    \vspace{-4mm}
    \caption{\textbf{Case 6}, R3 -- Relational -- RuleZero.}
    \label{fig:case_part6}
    \vspace{0mm}
\end{figure*}

\begin{figure*}[t]
    \begin{center}
        \includegraphics[width=\linewidth]{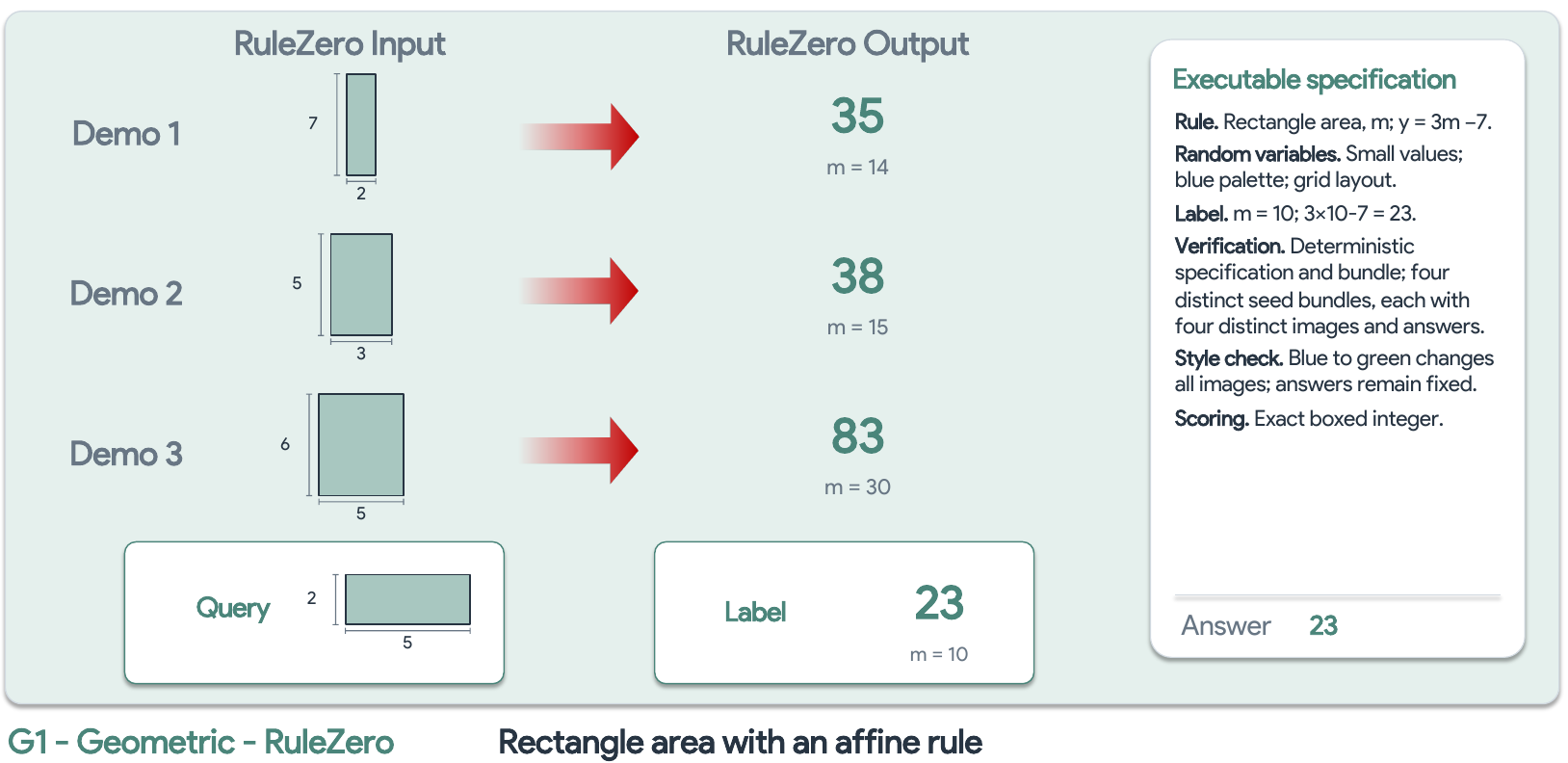}
    \end{center}
    \vspace{-4mm}
    \caption{\textbf{Case 7}, G1 -- Geometric -- RuleZero.}
    \label{fig:case_part7}
    \vspace{0mm}
\end{figure*}

\begin{figure*}[t]
    \begin{center}
        \includegraphics[width=\linewidth]{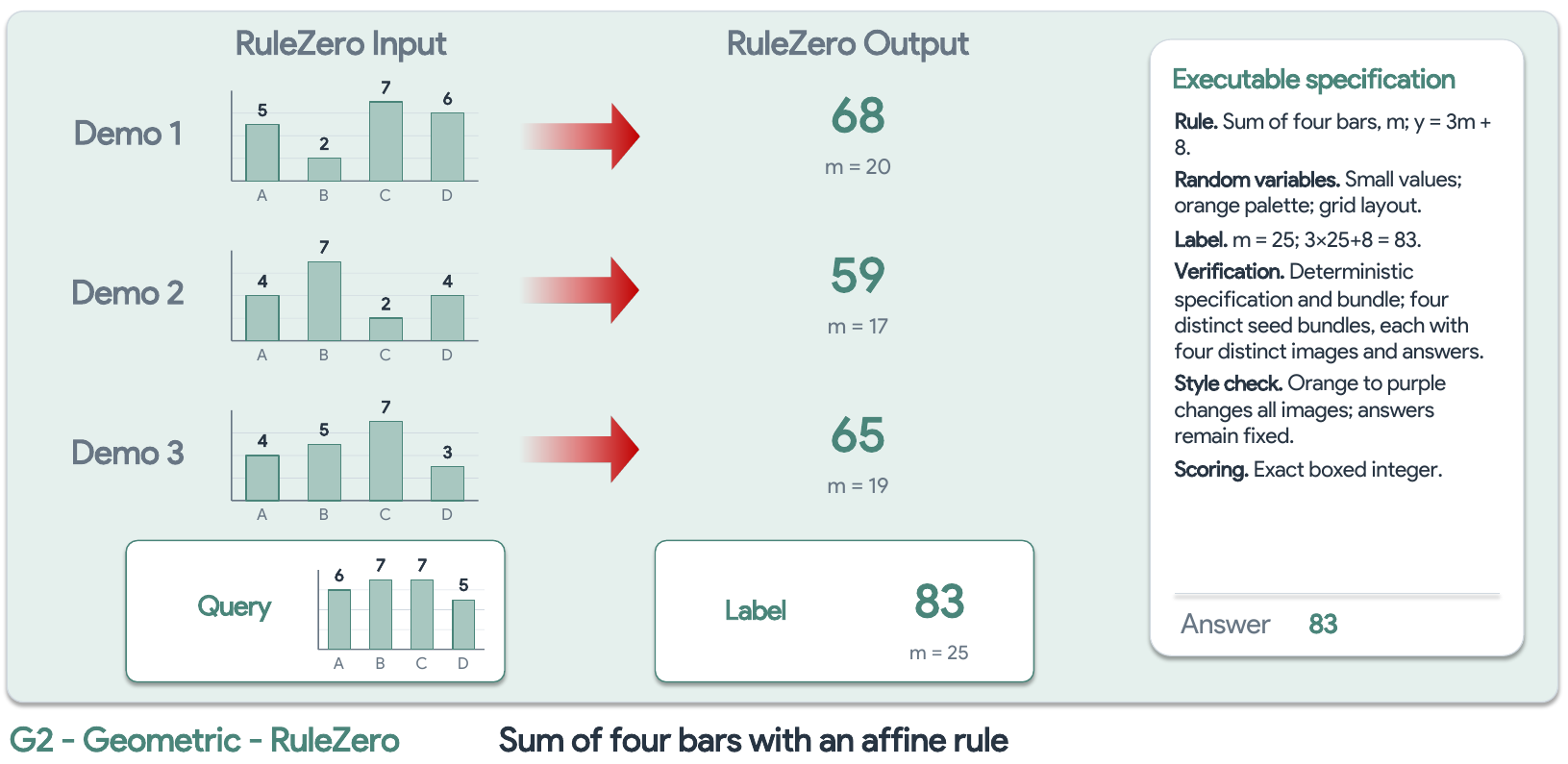}
    \end{center}
    \vspace{-4mm}
    \caption{\textbf{Case 8}, G2 -- Geometric -- RuleZero.}
    \label{fig:case_part8}
    \vspace{0mm}
\end{figure*}

\begin{figure*}[t]
    \begin{center}
        \includegraphics[width=\linewidth]{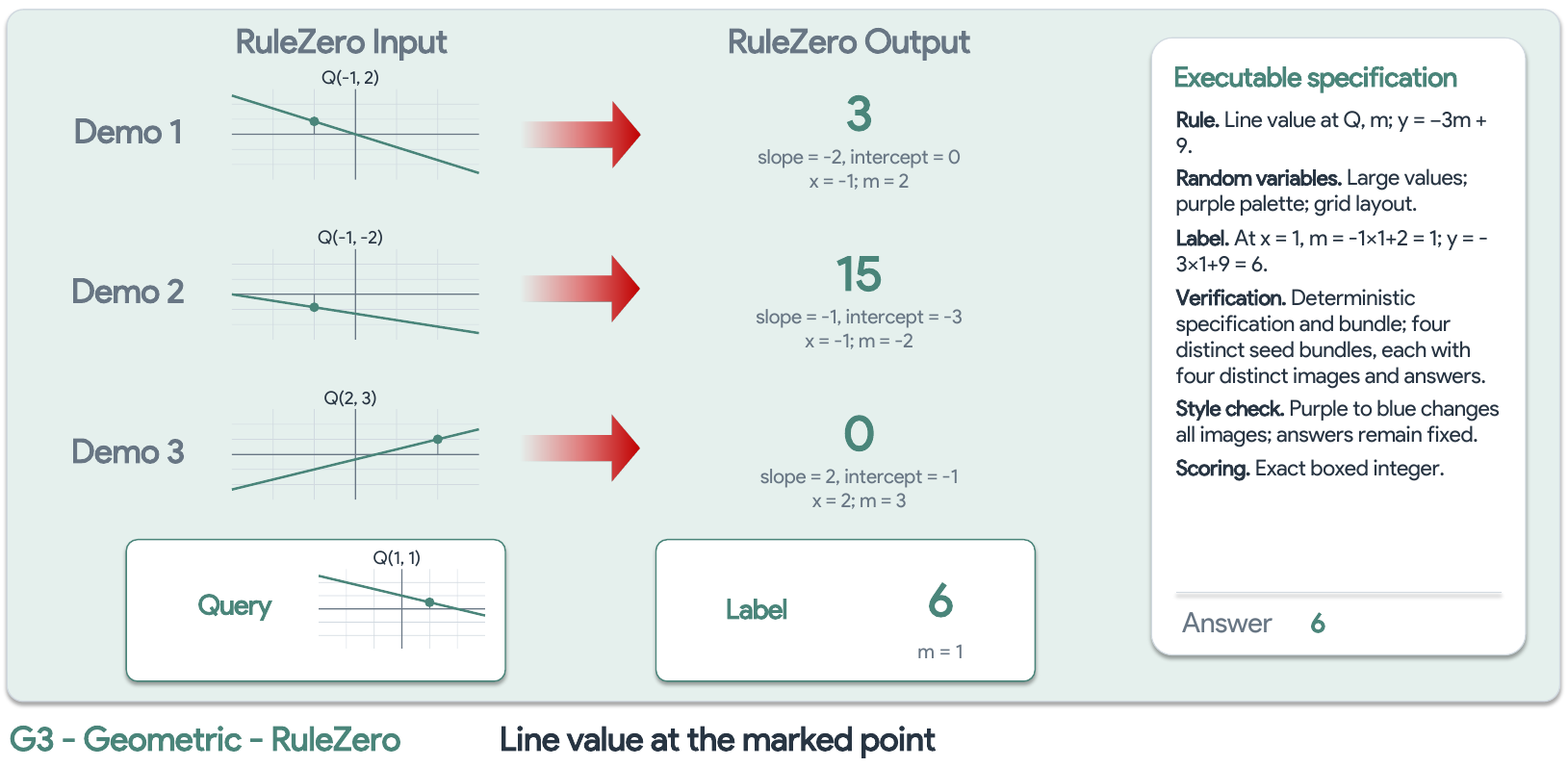}
    \end{center}
    \vspace{-4mm}
    \caption{\textbf{Case 9}, G3 -- Geometric -- RuleZero.}
    \label{fig:case_part9}
    \vspace{0mm}
\end{figure*}

Figures~\ref{fig:case_part1}--\ref{fig:case_part9} present nine tasks generated during the actual training of Qwen3.5-9B, with three complete records from each of the Logical, Relational, and Geometric families. These records make the relationship between the task context, query, and reference answer explicit.

Each Logical panel includes all three input/output demonstrations and the query with its full output grid, allowing readers to check whether the same transformation explains every pair. Each Relational panel shows the matrix, all A--H candidates, the governing rules, the distractor axes, and the answer. These annotations indicate which constraints the correct choice satisfies and how the distractors depart from them. Each Geometric panel contains three labeled images and the query image, alongside scene variables, the hidden equation, and the reference label, making the numerical computation traceable to the rendered configuration. The labeled demonstrations provide evidence for inferring the equation before applying it to the query.

All examples are replayed training records. Their labels are obtained by executing the underlying programs before rendering. Query answers are displayed here for inspection and withheld from the Solver, which must infer the required transformation or relations from the visible task context.

\end{document}